%% file: main.tex
\documentclass[twoside,11pt]{article}

\usepackage{blindtext}

\usepackage[abbrvbib, preprint]{jmlr2e}

\usepackage{caption}
\usepackage{microtype}
\usepackage{amsmath} 
\usepackage{amsfonts}

\usepackage{centernot}

\usepackage{makecell}
\usepackage{pifont}
\usepackage{multirow}
\usepackage{tikz}
\usepackage{graphicx}

\usepackage{algorithm}
\usepackage{algorithmic}

\usepackage{longtable,amssymb}

\usepackage[table]{xcolor}

\definecolor{tablebetter}{HTML}{E7F0F7}
\definecolor{tableworse}{HTML}{FBEBDD}
\definecolor{tablegray}{HTML}{EEEEEE}

\usepackage{newfloat}
\usepackage{listings}
\DeclareCaptionStyle{ruled}{labelfont=normalfont,labelsep=colon,strut=off} %
\floatstyle{ruled}
\newfloat{listing}{tb}{lst}{}
\floatname{listing}{Listing}

\usepackage{booktabs}

\usetikzlibrary{
  arrows.meta,
  calc,
  positioning,
  shapes.geometric,
  fit
}

\usepackage{lastpage}

\ShortHeadings{Learning Instance-Specific Neural Decision Trees}{Piaggesi, Spinnato, Cinquini and Guidotti}
\firstpageno{1}

\begin{document}

\title{Learning Instance-Specific Neural Decision Trees with Hypernetworks}

\author{\name Simone Piaggesi \email simone.piaggesi@di.unipi.it\\
\name Francesco Spinnato \email francesco.spinnato@unipi.it\\
\name Martina Cinquini \email martina.cinquini@di.unipi.it\\
\addr Department of Computer Science, University of Pisa, Italy
\AND
\name Riccardo Guidotti \email riccardo.guidotti@unipi.it\\
\addr Department of Computer Science, University of Pisa, Italy\\
ISTI-CNR Pisa, Italy
}

\editor{}

\maketitle

\begin{abstract}%
Decision trees are widely used for their conceptual simplicity and inherently interpretable rule-based structure. 
However, their interpretability is typically achieved through a single global model, which can limit predictive performance on complex tabular tasks, compared with modern black-box methods.
Moreover, many decision-support applications primarily require explanations of individual predictions, rather than global model understanding.
Motivated by this, we introduce Hypernetwork-based Neural Decision Trees (\textsc{hndt}), an end-to-end framework for learning instance-specific decision trees with hypernetworks. 
By combining the expressive power of deep neural networks with the interpretability of decision trees,
\textsc{hndt} derives its predictive capacity from a continuum of locally adapted trees rather than a single global tree.
Each generated tree operates directly in the original feature space, providing human-readable if--then 
rules that explain its prediction.
Unlike post-hoc explanation methods, \textsc{hndt} produces intrinsic, rule-based explanations directly from its predictive mechanism, without relying on external approximations.
Experiments on diverse tabular benchmarks show that \textsc{hndt} outperforms linear models and conventional decision trees, while achieving predictive performance comparable to multilayer perceptrons, instance-specific linear predictors, and explainable boosting machines. These results demonstrate the potential of \textsc{hndt} for accurate and intrinsically interpretable tabular learning.
\end{abstract}


\section{Introduction}
\label{sec:intro}
Decision Trees (DTs) are among the most interpretable models in machine learning because their hierarchical structure makes each prediction traceable along a root-to-leaf path, yielding explicit 
if--then
rules~\citep{breiman2017classification,quinlan2014c4}. 
Although the \textit{global} tree remains valuable for understanding overall model behavior, many decision-support applications primarily require case-level justifications, i.e., why a particular outcome was assigned to a specific instance~\citep{ribeiro2016should,miller2019explanation,bodria2023benchmarking}. 
We therefore focus on \textit{individual} 
rule-based
explanations, represented by the active decision path, 
which states the conditions supporting an outcome and makes the prediction process directly traceable~\citep{murdoch2019definitions}, offering
a cognitively plausible alternative to feature-attribution scores~\citep{furnkranz2020cognitive}. 
Prior user studies further indicate that rule-based explanations can help users understand model behavior more accurately and with less effort than local linear explanations~\citep{ribeiro2018anchors}, reinforcing the enduring relevance of DTs in eXplainable Artificial Intelligence (XAI).

Despite these advantages, classical DTs rely on hard, non-differentiable splits and greedy induction procedures~\citep{breiman2017classification}, reflecting the combinatorial and non-convex nature of optimal tree learning~\citep{DBLP:journals/pami/SuarezL99}. 
Although differentiable variants of DTs enable gradient-based
training~\citep{li2025survey}, single differentiable DTs
remain generally less competitive than modern black-box models
on tabular data~\citep{somvanshi2026survey}.
In contrast, tree ensembles have long been among the most competitive approaches to tabular learning~\citep{shwartz2022tabular}, with
prominent examples including Random Forest~\citep{breiman2001random}, 
XGBoost~\citep{chen2016xgboost}, and CatBoost~\citep{prokhorenkova2018catboost}.
Despite recent advances in tabular deep learning, these methods
remain strong and widely adopted.
However, both paradigms achieve strong predictive performance at the expense of intrinsic transparency.
Neuro-symbolic approaches~\citep{bhuyan2024neuro} 
seek to reconcile
neural learning with symbolic reasoning, but often lack the
architectural simplicity of tree-based models.
Thus, bridging the gap between the rule-based reasoning of DTs and the predictive strength of deep models remains a central open challenge.

\begin{figure}[t]
    \centering
    \includegraphics[trim={0 10mm 0 10mm}, clip, width=\columnwidth]{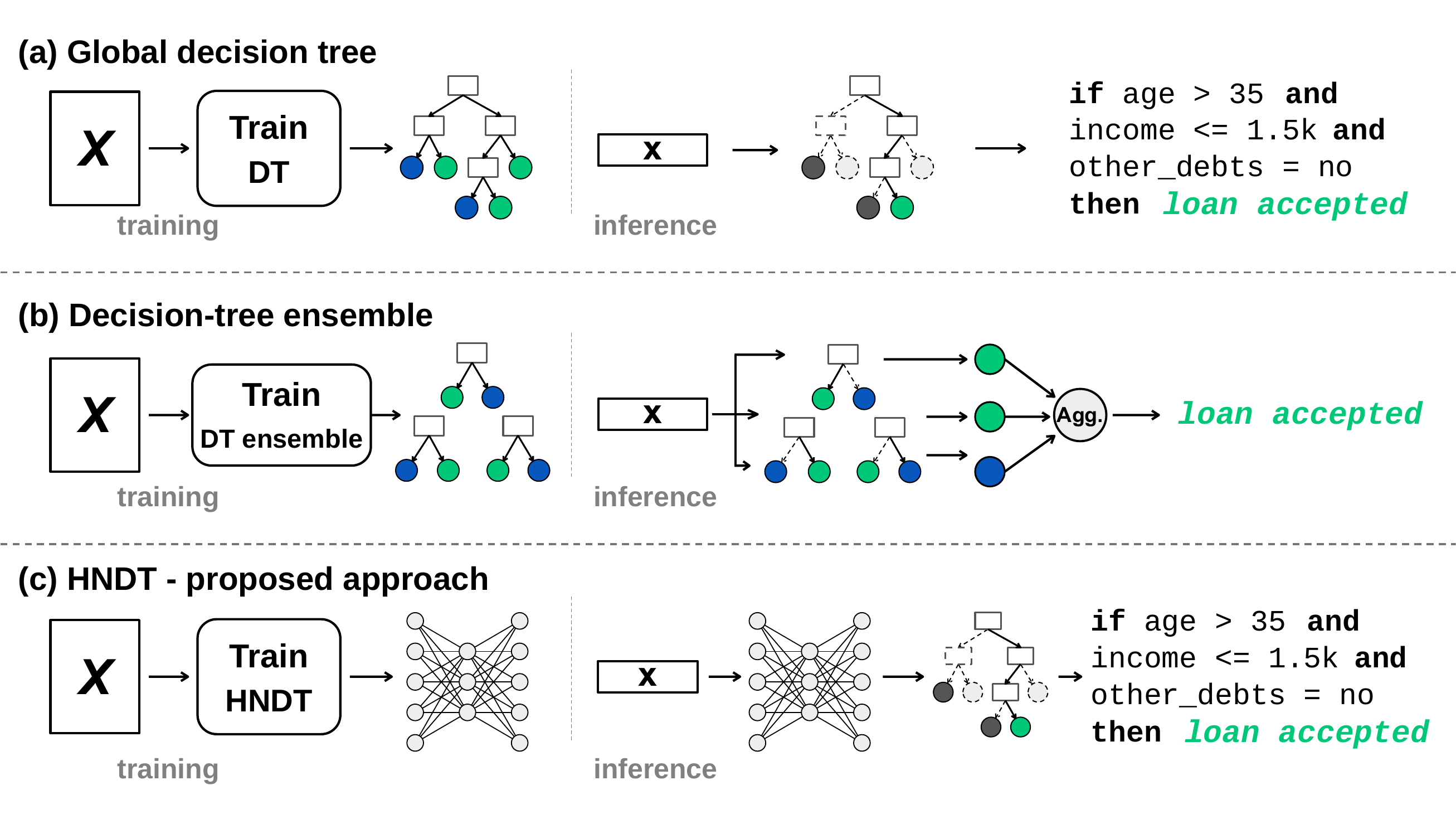}
    \caption{Comparison of (a) a global DT, (b) a DT ensemble, and (c) \textsc{hndt}. Each row shows the training phase followed by the inference phase. The global DT applies a single fixed tree to all instances, with the active path providing an explicit decision rule. The DT ensemble aggregates outputs from multiple trees, sacrificing rule-based interpretability. In contrast, \textsc{hndt} generates an instance-specific DT, and evaluates it on that same input,  with the active path providing both the prediction and its explicit decision rule.}
    \label{fig:hndt}
\end{figure}

In this work, we introduce Hypernetwork-based Neural Decision Trees (\textsc{hndt}), an architecture that combines the expressive power of deep neural networks with local rule-based interpretability. 
\textsc{hndt} leverages a deep hypernetwork to generate instance-specific oblivious DTs, whose regular split structure enables compact differentiable parameterization while preserving human-readable root-to-leaf rules. 
Although ensembles of oblivious DTs have been widely recognized for their strong predictive performance on tabular data~\citep{prokhorenkova2018catboost, chen2024dofen}, we deliberately focus on using individual trees to preserve the interpretability of each prediction.
The \textsc{hndt} framework is trained end-to-end via gradient-based optimization, enabling the generation of locally accurate and intrinsically interpretable models.
Figure~\ref{fig:hndt} illustrates our proposal.
The top panel shows a classic \textit{global} DT, where a single tree is trained once and then applied unchanged to every test instance. 
In this setting, all predictions rely on the same fixed set of tree parameters. 
In contrast, the middle panel shows a DT \textit{ensemble}, which combines predictions from multiple trained trees. This can improve predictive performance, although the combined prediction no longer corresponds to a decision path through a single tree.
Instead,
the bottom panel of Figure~\ref{fig:hndt} illustrates \textsc{hndt}: during training, the model learns a hypernetwork rather than a single DT. 
At inference time, the hypernetwork generates the parameters of an \textit{instance-specific} 
oblivious 
DT, conditioned on the input sample. 
Each prediction is computed by this single tree, whose active path yields an explicit decision rule conditional on the generated parameters. 
The key advantage of \textsc{hndt} is that the explanation is not derived from a single global tree shared across instances, like in classical DTs. 
Instead, 
the hypernetwork locally adapts an oblivious tree to each input,  allowing each prediction to follow a tailored decision rule rather than the fixed structure that may not be equally suited to all instances.
This also contrasts with post-hoc surrogate approaches~\citep{ribeiro2016should}, where the decision model and the explanation model are distinct, potentially leading to explanation-prediction mismatch~\citep{rudin2019stop}. \textsc{hndt} instead derives its rules directly from the tree used to compute each prediction. Our experiments further show high local rule precision, indicating strong agreement with the full hypernetwork predictor among neighboring instances satisfying the extracted rules.

We summarize our contributions as follows:
\emph{(i)} we propose \textsc{hndt}, an end-to-end hypernetwork-based architecture that generates instance-specific DTs, combining the expressiveness of deep neural networks with rule-based interpretability; 
\emph{(ii)} we introduce a compact sub-path parameterization to make tree generation computationally tractable, and Jacobian penalties to encourage neighboring inputs to receive similar tree parameters. 
\emph{(iii)} we show empirically that \textsc{hndt} achieves predictive performance comparable to competitive neural classifiers and outperforms conventional interpretable methods; 
\emph{(iv)} we characterize the stability and consistency of the generated instance-specific rules and conduct ablation studies to assess the role of the key architectural and regularization components.

The rest of the paper is organized as follows.
Section~\ref{sec:related} reviews related works.
Section~\ref{sec:background} introduces the preliminaries, and Section~\ref{sec:method} presents our proposal.
Section~\ref{sec:experiments} reports the experimental results, and Section~\ref{sec:conclusion} concludes with future work.

\section{Related Work}
\label{sec:related}
Here, we present literature on differentiable DTs and hypernetworks related to our work.

\subsection{Differentiable Decision Trees}

Differentiable tree learning formulates decision-tree induction within \textit{gradient-based optimization}, relaxing the discrete split-selection and sample-routing operations of classical DTs while preserving tree-structured architecture.
\textsc{gradtree} \citep{marton2024gradtree} proposes an axis-aligned differentiable tree trained using a Straight-Through estimator to handle non-differentiable split functions. 
\textsc{dtsemnet}~\citep{panda2024vanilla} instead models oblique decision boundaries through a 
feed-forward ReLU network, 
effectively mimicking classical split logic within a continuous optimization framework. \citet{good2023} combine sparse feature learning with kernel-density decision trees by alternating updates of the feature transformation with complete refitting of a differentiable tree.
Other approaches include differentiable tree learning via quantized gradient descent~\citep{karthikeyan2022learning}, argmin differentiation~\citep{zantedeschi2021learning}, and the integration of conditional computation and of a sparse activation function for sample routing with differentiable tree structures~\citep{hazimeh2020tree}. 
Moreover, recent works propose differentiable \textit{ensembles} to prioritize predictive performance over the interpretability of single-tree formulations.
\textsc{grande}~\citep{marton2024grande} extends \textsc{gradtree} by aggregating multiple differentiable trees with instance-specific weighting mechanisms. 
Other related approaches employ Oblivious DT (ODTs), i.e., trees constrained to use the same splitting feature and threshold at each depth level.
\textsc{node}~\citep{popov2020neural} and \textsc{dofen}~\citep{chen2024dofen} use ensembles of ODTs and show strong generalization and resistance to overfitting. 
The central tradeoff in this line of work is between predictive performance and interpretability. 
Differentiable tree methods based on a single global tree typically fall short of state-of-the-art ensemble techniques in terms of accuracy. 
In contrast, ensemble methods achieve stronger predictive results, but at the cost of reduced interpretability.

\subsection{Hypernetworks}

HyperNetworks (HNs)~\citep{chauhan2024hypernets} generate the parameters of a target network conditioned on an input signal, enabling flexible, 
\textit{context-dependent} 
modeling. 
HNs have been widely studied in meta-learning, continual learning, functional image representations, and predictive modeling~\citep{chauhan2024hypernets}. 
Recent advances in interpretable deep learning~\citep{ji2025comprehensive} suggest that accuracy and interpretability can be jointly achieved 
with HNs. 
Specifically, instance-specific HNs have demonstrated strong potential in XAI. In their seminal work, \citet{alvarez2018towards} proposed \textsc{senn} to generate local models by learning prototype instances through an HN encoder. 
More recently, \textsc{illume}~\citep{piaggesi2025illume} employed an HN to learn transparent local surrogate models for post-hoc explanations, while 
\textsc{imn}~\citep{kadra2024interpretable} trained instance-specific linear predictors, 
offering local explainability by design.
However, these methods typically 
rely on
feature-attribution explanations, whereas decision rules explicitly describe sufficient conditions 
for a prediction. Prior work suggests that rule-based explanations are more cognitively plausible and support 
less effortful reasoning about model behavior than local linear explanations~\citep{furnkranz2020cognitive,ribeiro2018anchors}.

\smallskip
Overall, a gap remains between \textit{high predictive performance} and \textit{tree-based decision rule explanations}. 
Our work addresses this limitation using HNs to generate effective and interpretable \textit{instance-specific} DTs.

\section{Preliminaries}
\label{sec:background}

Let $\langle X, Y \rangle$ be a labeled dataset of $n$ instances, where $X = \{\mathbf{x}_1, \dots, \mathbf{x}_n\} \subseteq \mathcal{X} \subseteq \mathbb{R}^m$ is the input space with $m$ features, and $Y = \{y_1, \dots, y_n\} \subseteq \mathcal{Y}$ the corresponding labels.
Each instance $\mathbf{x} = \{x_1, \dots, x_m\}$ is described by $m$ feature values, with $x_j$ the $j$-th feature.
We focus on classification, with $\mathcal{Y} \subseteq \{0,1\}^c$ and $c$ classes.

\subsection{Decision Trees and Oblivious Trees}
A DT consists of internal decision (split) nodes $\mathcal{V}_\mathrm{int}$ and prediction (leaf) nodes $\mathcal{V}_\mathrm{leaf}$. 
Each leaf $\eta \in \mathcal{V}_\mathrm{leaf}$ predicts a class $\widehat{k}_{\eta} \in \{1,\dots,c\}$, while each internal node $\nu \in \mathcal{V}_\mathrm{int}$ is associated with a split function 
$\delta(\cdot ; \boldsymbol{\beta}_\nu, \kappa_\nu) : \mathcal{X} \rightarrow \{0,1\}^d$, 
parameterized by thresholds $\boldsymbol{\beta}_\nu \in \mathbb{R}^{d-1}$ and a feature index $\kappa_\nu \in \{1,\dots,m\}$, and where $d$ is the number of outgoing branches for each internal node. 
In the following, we assume 
perfect~\citep{breiman2017classification}, 
axis-aligned binary trees ($d=2$) with hard routing.
Under hard routing, each internal node deterministically assigns 
an input to exactly one of its outgoing branches.
Since $d=2$, $\beta_\nu$ is a scalar, and the branch taken 
at node $\nu$ is the boolean
$r_\nu(\mathbf{x}) = \mathbf{1}\{x_{\kappa_\nu} > \beta_\nu\}$,
where $\mathbf{1}\{\cdot\}$ denotes the indicator function 
and $r_\nu \in \{0,1\}$ (from now on, $\{\swarrow, \searrow\}$) 
indicates the left/right branch, respectively.
A prediction is obtained by traversing the decision nodes $\mathcal{P}_{\eta} \subset \mathcal{V}_\mathrm{int}$ along the root-to-leaf path from $\nu$=$\mathit{root}$ to $\eta$.
Denoting by $\mathcal{P}^{(-)}_{\eta}$ and $\mathcal{P}^{(+)}_{\eta}$ the right- and left-branch nodes along the path $\mathcal{P}_{\eta}$,
the corresponding 
set of 
conditions justifying the prediction defines a \emph{decision rule} $\mathcal{R}_{\eta} = \{x_j \in (v_{j,\eta}^{(-)}, v_{j,\eta}^{(+)}]\}_{j=1}^m$, where 
$$
v_{j,\eta}^{(-)}
=
\max_{\nu\in\mathcal P_\eta^{(-)}:\,\kappa_\nu=j}\beta_\nu,
\qquad
v_{j,\eta}^{(+)}
=
\min_{\nu\in\mathcal P_\eta^{(+)}:\,\kappa_\nu=j}\beta_\nu,
$$
with the conventions  $v_{j,\eta}^{(-)}{=}{-}\infty$ and $v_{j,\eta}^{(+)}{=}{+}\infty$ when the corresponding set is empty.
Decision rule $\mathcal{R}_{\eta}$ 
is a \emph{local explanation} for any instance $\mathbf{x}$ routed at leaf $\eta$
and identifies the region of the input space satisfying all path conditions.

Oblivious Decision Trees (ODTs)~\citep{prokhorenkova2018catboost} are a structured variant of classical DTs in which all internal nodes at the same depth share the same splitting feature and threshold. 
Thus, the split depends only on the tree level and not on the specific path. 
An ODT of depth $t$ can be represented as a table with $2^t$ entries, corresponding to all combinations of the $t$ binary splits~\citep{lou2O17bdt}. 
This design is less prone to overfitting~\citep{prokhorenkova2018catboost}, and enables efficient inference by computing the $t$ splits in parallel.
While DTs and ODTs have similar representational capacity in principle, ODTs impose stronger restrictions on the number of distinct splits
at a fixed depth $t$: a 
binary DT has up to $|\mathcal{V}_\mathrm{int}| = 2^t - 1$ internal nodes and $|\mathcal{V}_\mathrm{leaf}| = 2^t$ leaves, allowing up to $2^t - 1$ distinct splits, whereas an ODT is limited to at most $t$ splitting conditions.

\subsection{Deep Neural Decision Trees}
\label{sec:dndt}

Differentiable DTs replace hard routing with soft assignments,
enabling gradient-based optimization~\citep{kontschieder2016deep, li2025survey}.
Deep Neural Decision Trees (\textsc{dndt})~\citep{yang2018deep} implement this
principle through differentiable feature binning, jointly learning
split thresholds and leaf class logits.
Each feature has $d\geq 2$ bins shared across paths, and each bin combination defines a leaf. 
In the resulting ODT, each path tests every feature exactly once, eliminating the need to learn which feature to split at each node.
Since split thresholds define the boundaries between adjacent bins,
they are also referred to as \emph{cut-points}. We use the two terms interchangeably throughout the paper.

We focus on binary splits, for which \textsc{dndt} learns one cut-point per
feature, collected in $\boldsymbol{\beta} \in \mathbb{R}^{m}$,
and leaf class logits $\mathbf{Z} \in \mathbb{R}^{2^m \times c}$,
where $m$ and $c$ denote the numbers of input features and classes,
respectively.
Together, these parameters define the  differentiable tree  function $f(\cdot ; \boldsymbol{\beta}, \mathbf{Z}): \mathcal{X} \rightarrow \mathcal{Y}$.
Given an input $\mathbf{x}$, the soft binning vector for feature $j$ is
\(
\mathbf{s}_j(\mathbf{x};\beta_j)
=
\operatorname{softmax}
\left(
\frac{\mathbf{w}x_j+\mathbf{a}_j}{\tau}
\right)
\in [0,1]^2,
\)
where $\mathbf{w}=\{1,2\}$ is fixed, $\mathbf{a}_j=\{0,-\beta_j\}$, 
and temperature $\tau>0$ controls assignment sharpness (smaller $\tau$ yields near-hard binning).
The per-feature assignments are combined via Kronecker product to compute the (soft) routing vector $\boldsymbol{\mu}(\mathbf{x} ; \boldsymbol{\beta}) =\bigotimes_{j=1}^m \mathbf{s}_j(\mathbf{x};\beta_j) \in [0,1]^{2^m}$.
Each component $\mu_\eta$ gives the routing probability associated
with a root-to-leaf path, corresponding to a unique combination of
feature bins.
These probabilities weight the leaf logits to produce the class
probabilities:
\(
\hat{y}(\mathbf{x})
=
f(\mathbf{x};\boldsymbol{\beta},\mathbf{Z})
=
\operatorname{softmax}
\left(
\boldsymbol{\mu}(\mathbf{x};\boldsymbol{\beta})^{\top}
\mathbf{Z}
\right).
\)
Under hard routing, $\boldsymbol{\mu}$ becomes one-hot and selects
a single leaf.
Since all components are differentiable, the cut-points
$\boldsymbol{\beta}$ and leaf logits $\mathbf{Z}$ are jointly learned with backpropagation.
For each observation, the cross-entropy loss is
$
\ell^f(\mathbf{x}_i, y_i; \boldsymbol{\beta}, \mathbf{Z}) = - \sum_{k=1}^c y_{i,k}\log f_k(\mathbf{x}_i;\boldsymbol{\beta}, \mathbf{Z}),
$ 
where $y_{i,k}$ denotes the one-hot encoded ground-truth.
We underline that this formulation yields soft labels even if $\mathcal{Y}$ is the space of hard labels; predicted classes will be given by 
\(\hat{k}(\mathbf{x}) = \underset{k=1,\dots,c}{\arg\max}~ f_k(\mathbf{x}_i;\boldsymbol{\beta}, \mathbf{Z})\). 
Denoting the dataset-averaged loss as $\mathcal{L}^{f}( \boldsymbol{\beta}, \mathbf{Z})
= \frac{1}{n}\sum_{i=1}^{n}\ell^{f}(\mathbf{x}_i,y_i ; \boldsymbol{\beta}, \mathbf{Z})$,
training minimizes
$\boldsymbol{\beta}^*, \mathbf{Z}^* = 
\underset{\boldsymbol{\beta}, \mathbf{Z}}{\arg\min}~ \mathcal{L}^{f}( \boldsymbol{\beta}, \mathbf{Z}).$

\textsc{dndt} may learn inactive cut-points, i.e., thresholds that assign all instances in the dataset to the same branch under hard routing.  When all cut-points associated with a feature are inactive, the feature is effectively excluded from the prediction process, analogously to a 
conventional DT never selecting that feature for splitting.
Although this implicit pruning mechanism reduces the effective 
complexity of the tree, it does not alleviate its 
scalability issues:
the tensor-product construction enumerates all feature-bin
combinations, so the number of leaf parameters grows exponentially
with $m$.
To address this limitation, \citet{yang2018deep} proposed an ensemble
of small \textsc{dndt}s trained on random feature subsets, improving
scalability at the cost of single-tree interpretability.

\subsection{Hypernetworks}
In standard neural networks~\citep{goodfellow2016deep}, learning optimizes parameters (weights) $\mathbf{\Phi}$ defining a function
$f(\cdot ; \mathbf{\Phi}):\mathcal{X}\rightarrow \mathcal{Y}$.
During the forward pass, an input $\mathbf{x} \in \mathcal{X}$ yields $\hat{y}=f(\mathbf{x} ; \mathbf{\Phi})$.
In the backward pass, given the true label $y \in \mathcal{Y}$, 
gradients of the loss $\ell(\mathbf{x},y;\mathbf{\Phi})$ with respect to $\mathbf{\Phi}$ are computed via backpropagation and used to update the parameters through gradient-based optimization.
After convergence, the optimized weights $\mathbf{\Phi}^*$ are used for inference through $f(\cdot ; \mathbf{\Phi}^*)$.

Hypernetworks (HNs) generate the parameters $\mathbf{\Phi}$ of a target network $f$.
Let $h(\cdot;\mathbf{\Theta})$ be a hypernetwork with learnable parameters $\mathbf{\Theta}$ and context space $\mathcal K$. 
Given a context vector $\boldsymbol{\zeta} \in \mathcal{K}$, $h$ outputs the target parameters
$\mathbf{\Phi}=h(\boldsymbol{\zeta};\mathbf{\Theta})$~\citep{chauhan2024hypernets}.
Predictions are computed as $\hat{y}=f(\mathbf{x} ; h(\boldsymbol{\zeta} ; \mathbf{\Theta}))$. 
In backpropagation, gradients flow through both networks to update $\mathbf{\Theta}$, while $\mathbf{\Phi}$ is learned implicitly. 
In our setting, we use $\mathcal{K} \equiv \mathcal{X}$.

\section{Hypernetwork-based Neural Decision Trees}
\label{sec:method}
In this section, we present \textsc{hndt}, a neural tree-based learning framework that produces both predictions and instance-level explanations in the form of human-readable decision rules.
We recall that our focus is on decision-support settings in which case-level, i.e., individual, justification is the primary interpretability requirement. 
Indeed, in domains such as healthcare, finance, or policy-making, decisions must be justified at the level of a single case, while the overall model logic may be too complex to interpret meaningfully~\citep{kim2026transparency, lipton2018mythos}.
This calls for models whose interpretability is inherently local.
Unlike classical DTs, 
where local explanations derive from a single global structure, 
\textsc{hndt} uses a HN to generate a tailored tree for each input.
It thus provides \emph{structural local interpretability}: the same model produces both the prediction and its decision-rule explanation.

The key observation underlying \textsc{hndt} is that
any instance-specific rule, 
$\mathcal{R}_\mathbf{x} {=} \{x_j \in (v_{j,\mathbf{x}}^{(-)}, v_{j,\mathbf{x}}^{(+)}]\}_{j=1}^m$, 
can be expressed as the active path of a suitably constructed ODT. 
Therefore, although an ODT is more constrained than a classical DT as a global model, \textit{it is sufficiently expressive to provide an individual decision rule}. Instead of encoding all instance-specific rules in a single DT,
we leverage HNs to generate input-specific ODTs. Each 
tree only needs to encode the local rule $\mathcal{R}_\mathbf{x}$ explaining the 
prediction, while the HN acts as global model, regularized to produce similar trees for nearby inputs.
Consequently, the model can adapt its decision structure to
different inputs rather than relying on a single global DT.
To realize this idea, we leverage the differentiable formulation of \textsc{dndt} to define our target architecture.
Formal equivalence is established for local \textsc{dndt}s with 
$d\geq3$ bins per feature (see Appendix~\ref{app:theorems} 
for the proof). In our empirical analysis, however, we consider 
binary \textsc{dndt}s ($d=2$) to obtain a more compact architecture 
and ensure a consistent comparison with existing binary DTs.

\subsection{From Learning Tree Parameters to Tree Functions}
\label{sec:trees_learning}

\begin{figure*}[t]
    \centering
    \includegraphics[trim={11mm 30mm 9mm 42mm},clip,width=0.95\textwidth]
{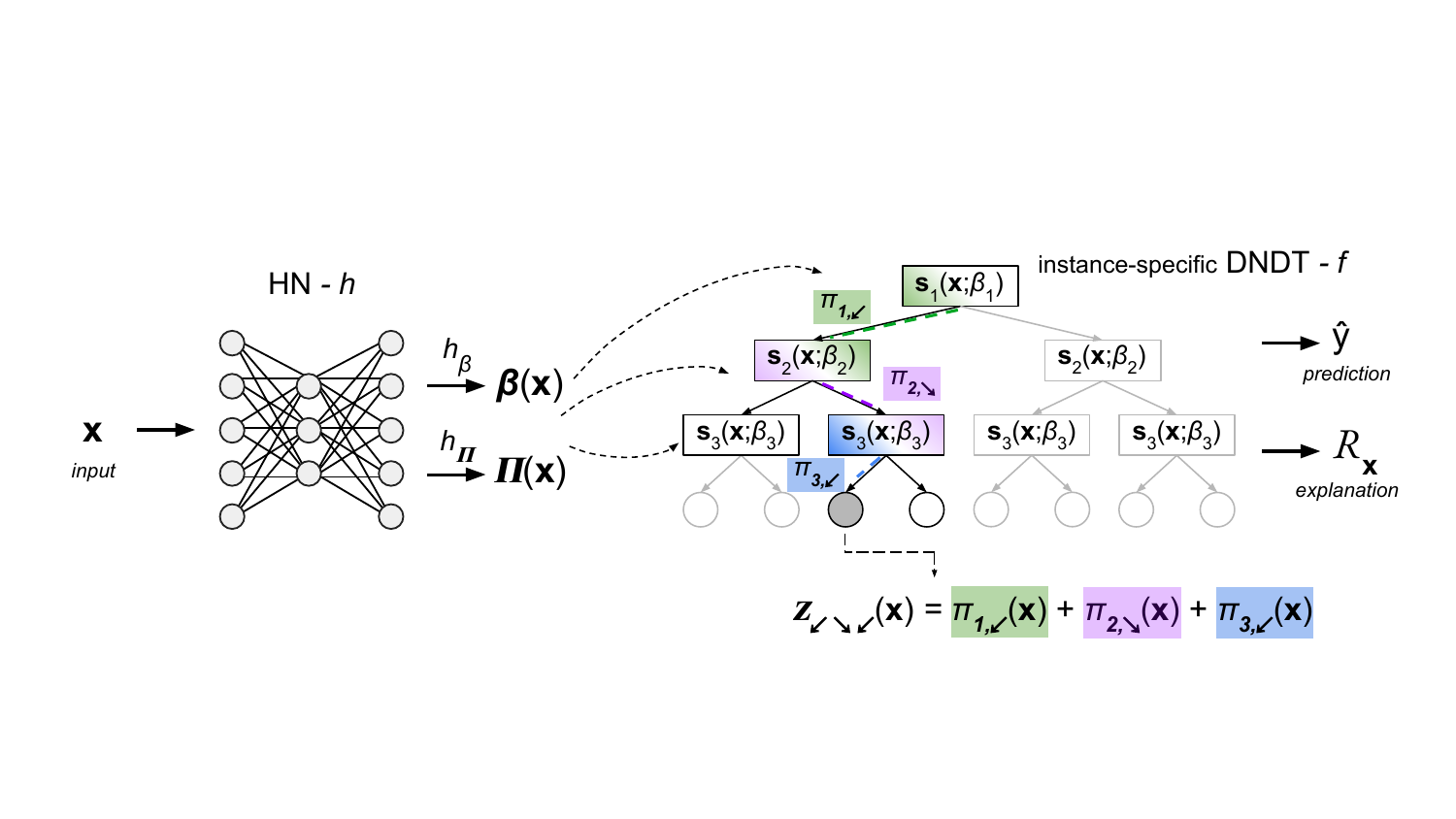}
    \caption{\textsc{hndt} 
    conceptual
    overview. The HN $h=\langle h_\beta, h_\mathit{\Pi} \rangle$ takes an input $\mathbf{x}$ and generates instance-specific thresholds $\boldsymbol{\beta}(\mathbf{x})$ and class-scores $\boldsymbol{\mathit{\Pi}}(\mathbf{x})$.  They define an instance-specific \textsc{dndt} $f$ with parameters $\mathcal{T}(\mathbf{x}) = \langle \boldsymbol{\beta}(\mathbf{x}), \boldsymbol{\mathit{\Pi}}(\mathbf{x})\rangle$.  
    The highlighted depth-three path, routed by per-feature binnings $\mathbf{s}_j(\mathbf{x}, \beta_j)$,  takes the left, right, and left branches, 
    giving the logit vector for the selected leaf 
    \(\mathbf{z}_\eta(\mathbf{x})=\boldsymbol{\pi}_{1,\swarrow}(\mathbf{x})+\boldsymbol{\pi}_{2,\searrow}(\mathbf{x})+\boldsymbol{\pi}_{3,\swarrow}(\mathbf{x})\) under hard routing. The function $f$ produces the prediction $\hat{y} = f(\mathbf{x}; \mathcal{T}(\mathbf{x})) = \text{softmax}(\mathbf{z}_\eta(\mathbf{x}))$.
    The selected thresholds $\{\beta_1(\mathbf{x}),\beta_2(\mathbf{x}),\beta_3(\mathbf{x})\}$ denote lower/upper bounds in the local decision rule $\mathcal{R}_{\mathbf{x}}$.}
    \label{fig:hndt_overview}
\end{figure*}

The 
\textsc{dndt} (Section~\ref{sec:dndt}) uses the same cut-points
$\boldsymbol{\beta}\in\mathbb{R}^{m}$ and leaf-logit matrix
$\mathbf{Z}\in\mathbb{R}^{2^m\times c}$ for all inputs.
Instead, \textsc{hndt} uses the input $\mathbf{x}$ as context for
an HN $h = \langle h_\beta, h_\mathit{\Pi} \rangle$ 
to generate input-dependent cut-points \(\boldsymbol{\beta}(\mathbf{x})=h_\beta(\mathbf{x};\boldsymbol{\Theta}_\beta)\) and class-score parameters \(\boldsymbol{\mathit{\Pi}}(\mathbf{x})=h_\mathit{\Pi}(\mathbf{x};\boldsymbol{\Theta}_\mathit{\Pi})\).
The two component networks have learnable weights
$\mathbf{\Theta}_h = \langle \mathbf{\Theta}_\beta, \mathbf{\Theta}_\mathit{\Pi} \rangle$. 
Their output specifies an instance-specific \textsc{dndt}, \(\mathcal{T}(\mathbf{x})=\langle\boldsymbol{\beta}(\mathbf{x}),\boldsymbol{\mathit{\Pi}}(\mathbf{x})\rangle\), which defines the tree-based interpretable predictor \(f(\cdot;\mathcal{T}(\mathbf{x}))\).
\textsc{hndt} evaluates this tree at the input used to generate it, yielding \(\hat{y}(\mathbf{x}) =F(\mathbf{x})=f(\mathbf{x};\mathcal{T}(\mathbf{x}))\) with predicted class $\hat{k}(\mathbf{x})=\arg\max_k f_k(\mathbf x;\mathcal T(\mathbf x))$. 
\textsc{hndt} uses the same per-feature binning functions
$\mathbf{s}_j$ as \textsc{dndt}. 
During training, we approximate 
hard routing
through slope annealing~\citep{chung2017slope}, progressively reducing the softmax temperature while preserving differentiability. At inference time, we enforce exact hard routing through discrete branch-selection operations, so that the split conditions along the active path define the decision rule \(\mathcal{R}_{\mathbf{x}}\).
Although only the active root-to-leaf path is used to produce the prediction and its corresponding rule at inference time, we generate
the complete parameter set of the tree.
The oblivious structure inherently shares split
thresholds across paths, while generating the class logits of all
leaves enables differentiable training through soft routing over
the entire tree. Under hard routing, however, only the class logits
of the active leaf are required for prediction.

Here \(\boldsymbol{\mathit{\Pi}}(\mathbf{x})\) denotes the score
parameters of the generated tree. Since we aim to avoid the scalability limitations of \textsc{dndt}, rows of  \(\boldsymbol{\mathit{\Pi}}(\mathbf{x})\)  need
not correspond to individual leaves like in independently parameterized leaf logits $\mathbf{Z}$. Instead, we adopt a more compact score
parameterization (Section~\ref{sec:architecture_scalability}).
Figure~\ref{fig:hndt_overview} previews the proposed architecture.
Therefore, the HN (left in Figure~\ref{fig:hndt_overview}) acts as a \textit{parameter generator}, while the 
instance-specific
\textsc{dndt} (right in Figure~\ref{fig:hndt_overview}) serves as the \textit{predictive and explanatory model}. 
Training \textsc{hndt} replaces direct optimization of fixed \textsc{dndt} parameters with optimization of the parameter generator $h$:
\begin{equation}
\label{eq:hloss}
\mathbf{\Theta}_\beta^*, \mathbf{\Theta}_\mathit{\Pi}^* = 
\underset{\mathbf{\Theta}_\beta, \mathbf{\Theta}_\mathit{\Pi}}{\arg\min}~ 
\mathcal{L}^h (\mathbf{\Theta}_\beta, \mathbf{\Theta}_\mathit{\Pi}),
\end{equation}
where
$\mathcal{L}^h(\mathbf{\Theta}_\beta,\mathbf{\Theta}_\mathit{\Pi})
= \frac{1}{n}\sum_{i=1}^{n}
\ell^h(\mathbf{x}_i,y_i;
\mathbf{\Theta}_\beta,\mathbf{\Theta}_\mathit{\Pi})$
denotes the dataset-averaged training objective.
The per-instance loss 
\(\ell^h(
\mathbf{x}_i, y_i; \mathbf{\Theta}_\beta, \mathbf{\Theta}_\mathit{\Pi})\) combines the generated tree's prediction loss \(\ell^f(
\mathbf{x}_i, y_i;  \boldsymbol{\beta}(\mathbf{x}_i), \boldsymbol{\mathit{\Pi}}(\mathbf{x}_i))\) with smoothness regularization (Section~\ref{sec:architecture_smoothness}). Although we focus on classification, this formulation naturally extends to regression by replacing the classification softmax with a scalar output without softmax (i.e., similarly as with $c=1$) and adopting an appropriate regression loss as $\ell^f$.

The active path explains the prediction conditional on the generated tree \(\mathcal T(\mathbf x)\). Nevertheless, the mapping \(\mathbf{x}\mapsto \mathcal{T}(\mathbf{x})\) is learned by a deep HN, so it does not reveal how the hypernetwork assigns trees to other inputs: even if another instance \(\mathbf{u}\) satisfies the same prediction path as \(\mathbf{x}\), \(f(\mathbf u;\mathcal T(\mathbf x))\) need not equal \(F(\mathbf u)=f(\mathbf u;\mathcal T(\mathbf u))\). \textsc{hndt} therefore provides an instance-level tree-structured decision, while its tree-generation mechanism remains opaque. 
In Section~\ref{sec:stability}, we empirically assess the local fidelity of rule-based explanations,
measuring the agreement between the full \textsc{hndt} predictor \(F(\cdot)\) and the instance-specific decision rule induced by \(f(\cdot;\mathcal T(\mathbf x))\) within its covered neighborhood.

\subsection{Compact Sub-path Parameterization}
\label{sec:architecture_scalability}

Although theoretically appealing, a naive implementation of HN architecture
would generate a class-score vector for each of its \(2^m\) leaves, inheriting \textsc{dndt}'s scalability limitations.

To address this issue, we introduce an efficient encoding of oblivious decision paths. 
In the original \textsc{dndt}, the model learns per-class leaf logits for all $2^m$ decision paths, encoded through tensor products of 
binning vectors $\{\mathbf{s}_j(\mathbf{x};\beta_j)\}_{j=1}^m$. 
Since many paths share common sub-routes, assigning independent parameters to each leaf leads to severe over-parameterization.
To reduce this output size, we assign scores to consecutive sub-paths shared by multiple root-to-leaf paths. Specifically, for a sub-path length \(p\in\{1,\ldots,m\}\), we define a compact routing vector
\[
\boldsymbol{\mu}^{(p)}(\mathbf{x};\boldsymbol{\beta})
=\mathop{\Vert}_{q=1}^{m-p+1}
\bigotimes_{j=q}^{q+p-1}\mathbf{s}_j(\mathbf{x} ;\beta_j)
\]
where \(\Vert\) denotes concatenation. Each of the \(m-p+1\) blocks contains split scores for the \(2^p\) possible outcomes in its window. In the hard routing limit, exactly one entry per block is active, overall making $\mu^{(p)}$ a multi-hot vector. 
Thus, the HN generates a weight matrix
$\boldsymbol{\mathit{\Pi}}^{(p)}(\mathbf{x}) \in \mathbb{R}^{2^p(m-p+1) \times c}$ of sub-path class scores, giving prediction logits
$$\mathbf{z}^{(p)}\big(\mathbf{x};\mathcal{T}(\mathbf{x})\big)=[\boldsymbol{\mathit{\Pi}}^{(p)}(\mathbf{x})]^\top\boldsymbol{\mu}^{(p)}(\mathbf{x};\boldsymbol{\beta}(\mathbf{x})).$$ For fixed \(p\), the number of generated score vectors grows linearly with \(m\). At \(p=m\), the single window spans the full path and recovers the original leaf-score parameterization.
Figure~\ref{fig:hndt_overview} illustrates an example with $m=3$ and $p=1$. 
Since $p=1$, each sub-path corresponds to a single split and can be represented by $(x_j^{r_j})$, with $r_j \in \{\swarrow,\searrow\}$ denoting the boolean routing decision (left or right) taken at feature $x_j$. 
The green sub-path $(x_1^{\swarrow})$ spans from the root to its left child, the purple sub-path $(x_2^{\searrow})$ connects that node to its right child, while the blue sub-path $(x_3^{\swarrow})$ routes to the ending left child.
Together, these splits define the full root-to-leaf path $(x_1^{\swarrow}, x_2^{\searrow}, x_3^{\swarrow})$, which is one of the $2^{m=3}$ paths in a depth-3 binary tree.  
In \textsc{dndt}, each full path is parameterized independently, requiring $2^{m=3}$ per-class parameters. 
In contrast, using sub-paths of length $p=1$, we learn parameters locally at each split, requiring only $2^{p=1} \times 3$ per-class parameters, i.e., 2 possible outcomes per split.
Extending this example, for $m=5$ and $p=2$, length-2 overlapping sub-paths in $\mathcal{S}=\{(x_1^{r_1}, x_2^{r_2}), (x_2^{r_2}, x_3^{r_3}), (x_3^{r_3}, x_4^{r_4}), (x_4^{r_4}, x_5^{r_5})\}$ are used to parametrize the full path $(x_1^{r_1}, x_2^{r_2}, x_3^{r_3}, x_4^{r_4}, x_5^{r_5})$.
This reduces the number of per-class parameters from $2^{m=5}$ to $2^{p=2} \times 4$, since each of the $|\mathcal{S}|=4$ sub-paths has $2^{p=2}$ possible configurations.

The architecture mainly evaluated in this paper uses \(p\equiv1\).
Accordingly, 
 $\boldsymbol{\mathit{\Pi}}(\mathbf{x})\equiv\boldsymbol{\mathit{\Pi}}^{(1)}(\mathbf{x}) \in \mathbb{R}^{2m \times c}$ 
associates parameters to the $2m$ possible feature-split outcomes rather than to the full $2^m$ root-to-leaf paths.
Consequently, the logits predicted by the \textsc{dndt} are no longer obtained from independently learned leaf-scores,
but dynamically computed by aggregating the contributions generated by each split along the routing path:
$$\mathbf{z}^{(1)}\big(\mathbf{x};\mathcal{T}(\mathbf{x})\big) =\sum_{j=1}^{m}\sum_{r_j \in \{\swarrow, \searrow\}} \boldsymbol{\pi}_{j,r_j}(\mathbf{x}) s_{j,r_j}\big(\mathbf{x} ;\beta_j(\mathbf{x})\big),
$$
where binning $s_{j,r_j}(\mathbf{x};\cdot)=1$ iff branch $r_j \in \{\swarrow, \searrow\}$ is selected\footnote{$\mathbf{s}_j=\{s_{j,\swarrow}, s_{j,\searrow}\}$, with $s_{j,\swarrow} + s_{j,\searrow} = 1$.} at the split on feature $x_j$, and $\boldsymbol{\pi}_{j,r}(\mathbf{x}) \in \mathbb{R}^c$ denotes the class-score vector associated with the split outcome.
The final prediction is then obtained as $f(\mathbf{x};\mathcal{T}(\mathbf{x})) = \text{softmax}\big(\mathbf{z}^{(1)}(\mathbf{x};\mathcal{T}(\mathbf{x}))\big)$.
Hence, conditional on the HN-generated parameters, the  logit computation \(\mathbf{z}^{(1)}(\cdot;\mathcal{T}(\mathbf{x}))\) takes an additive form resembling a linear model, with feature-wise contributions determined by the outcomes of the corresponding splits. This additive formulation naturally aligns with the oblivious structure of the instance-specific \textsc{dndt}, as both are invariant to the ordering of feature-wise decisions.
Nevertheless, the full predictor remains nonlinear in the original input features, since the tree parameters themselves depend on \(\mathbf{x}\) through the nonlinear mapping learned by the HN.
This encoding preserves routing path identifiability while substantially reducing learnable parameters. 
From now we will refer to $\mathbf{z}^{(1)}(\mathbf{x})$ simply as $\mathbf{z}(\mathbf{x})$. 

\subsection{Tree Smoothness Regularization}
\label{sec:architecture_smoothness}

We introduce a regularization scheme for \textsc{hndt} to control the trade-off between local flexibility and shared structure.
Because \textsc{hndt} generates a different tree for each input $\mathbf{x}$, we regularize the HN so that the generated tree parameters $\boldsymbol{\beta}(\mathbf{x})$ and $\boldsymbol{\mathit{\Pi}}(\mathbf{x})$ vary smoothly over the data manifold. This encourages neighboring instances to receive structurally similar trees and thus similar rule-based explanations, while still allowing local adaptation.
Let
\[
\mathbf{J}^{h}_{\beta}(\mathbf{x})
= \frac{\partial \boldsymbol{\beta}(\mathbf{x})}{\partial \mathbf{x}}
\in \mathbb{R}^{m \times m},
\qquad
\mathbf{J}^{h}_{\mathit{\Pi}}(\mathbf{x})
= \frac{\partial \boldsymbol{\mathit{\Pi}}(\mathbf{x})}{\partial \mathbf{x}}
\in \mathbb{R}^{2mc \times m}
\]
be the Jacobian matrices of the generated thresholds and class scores,
respectively, where $\boldsymbol{\mathit{\Pi}}(\mathbf{x})$ is implicitly
treated as a vector.
The Jacobian of the prediction logits,
$\mathbf{J}^{z}(\mathbf{x}) \in \mathbb{R}^{c \times m}$,
governs the smoothness of the predictions, being the first term of the Taylor expansion with respect to input perturbations~\citep{hoffman2019robust}. Its entries can be computed as
\[
[\mathbf{J}^{z}(\mathbf{x})]_{k,j}
=
[\mathbf{J}^{f}(\mathbf{x})]_{k,j}
+\sum_{j'=1}^m
\frac{\partial z_k}{\partial \beta_{j'}}
[\mathbf{J}^{h}_{\beta}(\mathbf{x})]_{j',j}
+\sum_{k'=1}^{2mc}
\frac{\partial z_k}{\partial \mathit{\Pi}_{k'}}
[\mathbf{J}^{h}_{\mathit{\Pi}}(\mathbf{x})]_{k',j}
\]
where $\mathbf{J}^{f}(\mathbf{x})$ denotes the Jacobian of the fixed-\textsc{dndt} logits (i.e., with the generated parameters held fixed), while the other terms capture the additional dependence on the input induced by $\boldsymbol{\beta}(\mathbf{x})$ and $\boldsymbol{\mathit{\Pi}}(\mathbf{x})$.
Following~\citep{alvarez2018towards,piaggesi2025illume}, we penalize $\|\mathbf{J}_\beta^h(\mathbf{x})\|_{\mathrm F}^2$ and
$\|\mathbf{J}_{\mathit{\Pi}}^h(\mathbf{x})\|_{\mathrm F}^2$, defining the single-instance objective from Equation~\eqref{eq:hloss}:
$$\ell^h(\mathbf{x}, y; \mathbf{\Theta}_\beta,\mathbf{\Theta}_\mathit{\Pi})=
\ell^f(
\mathbf{x}, y ;  \boldsymbol{\beta}(\mathbf{x}), \boldsymbol{\mathit{\Pi}}(\mathbf{x})) +\lambda_\beta ||\mathbf{J}^{h}_{\beta}(\mathbf{x})||^2_{\mathrm F} + \lambda_\mathit{\Pi} ||\mathbf{J}^{h}_\mathit{\Pi}(\mathbf{x})||^2_{\mathrm F}.
$$
The hyperparameters $\lambda_\beta$ and $\lambda_\mathit{\Pi}$ regulate smoothness of $\boldsymbol{\beta}(\cdot)$ and $\boldsymbol{\mathit{\Pi}}(\cdot)$.
Setting $\lambda_\beta,\lambda_\mathit{\Pi}=0$ gets unregularized local trees without smoothness constraint; as these coefficients increase, variations of generated parameters with respect to the input are penalized, encouraging input-independent tree parameters
in the limit $\lambda_\beta,\lambda_\mathit{\Pi}\rightarrow\infty$.
This regularization interpolates between local and global models, allowing practitioners to balance interpretability, flexibility, and robustness.

\section{Experiments}
\label{sec:experiments}

We employ 20 real-world classification datasets from the UCI ML Repository (\url{https://archive.ics.uci.edu/ml/index.php}) and Kaggle (\url{https://www.kaggle.com/datasets}), including both binary and multi-class tasks following previous DT benchmarks~\citep{marton2024gradtree, bertsimas2017optimal}.
We apply standard scaling (zero mean, unit variance) to continuous variables and one-hot encoding to categorical variables.
For each dataset, we use stratified splits with 80\% reserved for model development and 20\% held out for testing. Within the first 80\%, 64\% is designated for training and 16\% for validation and early stopping (percentages of the full dataset).  Dataset details after preprocessing, including the number of test instances used for evaluation, are reported in Appendix~\ref{app:data}.

We compare \textsc{hndt} against various classification methods\footnote{
Source code available at \url{https://github.com/simonepiaggesi/hndt}. 
System: 
CPU 3.0 GHz × 36 Intel(R) Core i9, 252 GB RAM, GPU Nvidia RTX 6000 24GB.}:
\emph{(i)} interpretable white-boxes 
Logistic Regression (\textsc{logreg}), 
classic CART DTs (\textsc{cdt})~\citep{breiman2017classification}, and 
obliQue DTs (\textsc{qdt})~\citep{li2023manifold}; 
\emph{(ii)} differentiable trees 
\textsc{dndt}~\citep{yang2018deep}, 
\textsc{gradtree}~\citep{marton2024gradtree}, and \textsc{dtsemnet} (\textsc{dtsn})~\citep{panda2024vanilla};
\emph{(iii)} conventional non-tree neural networks 
Multi-Layer Perceptron (\textsc{mlp})~\citep{gorishniy2021revisiting} and 
\textsc{tabresnet}~\citep{kadra2021well};
\emph{(iv)} opaque tree-based ensemble, including
Random Forest (\textsc{rf})~\citep{breiman2001random},
CatBoost (\textsc{catb})~\citep{prokhorenkova2018catboost}, 
\textsc{grande}~\citep{marton2024grande}, and \textsc{dofen}~\citep{chen2024dofen}; \emph{(v)} interpretable additive and self-explaining models 
Explainable Boosting Machine (\textsc{ebm})~\citep{lou2013accurate}, and Interpretable Mesomorphic Networks (\textsc{imn})~\citep{kadra2024interpretable}; and \emph{(vi)} attention-based \textsc{tabnet}~\citep{arik2021tabnet}, and tabular foundation model \textsc{tabpfn}~\citep{hollmann2025tabpfn}.  For \textsc{dndt}, we adopt the same compact sub-path encoding with $p{=}1$ proposed for \textsc{hndt}, thereby overcoming the restriction in prior benchmarks~\citep{marton2024gradtree} that limited the former to datasets with $m\leq 12$.

For \textsc{hndt}, we use MLP as the backbone HN, with hidden-layer widths spaced logarithmically between the input and output dimensions. The MLP backbone internally embeds numerical features using Piecewise Linear Embedding (PLE) as proposed in~\citep{gorishniy2022}. As for standardization, PLE bins are fitted using statistics estimated from the training partition. 
To ensure a fair comparison, we employed in the \textsc{tabresnet} backbone of \textsc{imn}~\citep{kadra2021well} the same hidden-layer widths and numerical feature embeddings used in \textsc{hndt}. For the remaining competitors, we retain the original formulations to preserve their proposed architectures and interpretability mechanisms. Indeed, 
for models whose interpretability depends on the original features, 
numerical embeddings 
would obscure the meaning of learned conditions or coefficients.
This limitation does not apply when embeddings are used only in the HN backbone to generate the parameters of an interpretable predictor operating on the original features. 
To reduce the computational overhead of Jacobian regularization in \textsc{hndt}, we employ an efficient stochastic estimator with 1 random projection per sample~\citep{hoffman2019robust}. 

We perform Hyper-Parameter Optimization (HPO) using the multivariate Tree-structured Parzen Estimator (TPE) of the Optuna library~\citep{akiba2019optuna}.
Each model is tuned for up to 50 trials or a maximum wall-time of 9 hours, whichever occurs first.
Search spaces follow prior benchmarks~\citep{marton2024grande, kadra2024interpretable}, while restricting the number of tuned hyperparameters to at most six.
For each dataset, we select hyperparameters by minimizing cross-entropy loss through 4-fold cross-validation on the 80\% of data reserved for model development. During HPO, methods that use early stopping monitor the held-out fold
in each cross-validation split. After HPO, we fit
the selected models on the designated training partition (64\% of the
full dataset) and use the designated validation partition (16\%) for
early stopping where applicable.
All methods share the same
preprocessing pipeline, where feature standardization is fitted on each training
split only and then applied to the associated validation and test split.
Further experimental details are given in Appendix~\ref{app:data}.

\begin{table}[t]
\centering
\caption{Comparison across datasets: predictive performance
(AUPR-score) for all methods (left), numerical embedding and regularization ablations (top right), and explanation conciseness (bottom right).
Rows report mean paired differences ($\Delta$), wins/ties/losses, and two-sided Wilcoxon signed-rank Holm-adjusted $p$-values. 
The reference is \textsc{hndt}, except in the PLE block, where each model is compared with its own \texttt{raw} variant. Gray rows report the absolute mean score of \textsc{hndt}. Blue and orange shading indicate significantly better and worse
performance, respectively, for the method or variant relative to its reference ($p$-value$<0.05$).
Methods are ordered from best to worst mean difference for each metric.
}
\label{tab:aucpr_ranks}
\footnotesize
\setlength{\tabcolsep}{3pt}

\renewcommand{\arraystretch}{1.1}
\begin{tabular}{@{}rrrr}
\toprule
\multicolumn{4}{c}{AUPR-score: general comparison ($\uparrow$)} \\
\midrule
& $\Delta$(vs.\textsc{hndt}) & $w/t/l$ & $p$-value \\
\midrule

\rowcolor{tablebetter}
\textsc{tabpfn}         & $+0.0244$ & $18/0/2$ & $0.0002$ \\
\rowcolor{tablebetter}
\textsc{catb}         & $+0.0203$ & $15/0/5$ & $0.0186$ \\
\textsc{rf}         & $+0.0160$ & $13/0/7$ & $0.3391$ \\
\textsc{ebm}         & $+0.0126$ & $15/0/5$ & $0.1225$ \\

\textsc{grande}         & $+0.0061$ & $11/0/9$ & $1.0000$ \\
\textsc{dofen}         & $+0.0041$ & $11/0/9$ & $1.0000$ \\
\textsc{tabresnet}         & $+0.0002$ & $9/0/11$ & $1.0000$ \\

\rowcolor{tablegray}
\textsc{hndt}           & $\mathbf{0.8148}$ & & \\

\textsc{mlp}         & $-0.0059$ & $9/0/11$ & $1.0000$ \\
\textsc{dtsn}         & $-0.0105$ & $6/0/14$ & $1.0000$ \\
\textsc{imn}         & $-0.0136$ & $10/0/10$ & $1.0000$ \\

\textsc{tabnet}           & $-0.0156$ & $6/0/14$ & $0.2366$  \\

\rowcolor{tableworse}
\textsc{logreg}           & $-0.0422$ & $5/0/15$ & $0.0315$  \\
\rowcolor{tableworse}
\textsc{dndt}           & $-0.0554$ & $4/0/16$ & $0.0031$  \\
\rowcolor{tableworse}
\textsc{gradtree}           & $-0.0831$ & $1/0/19$ & $0.0002$  \\
\rowcolor{tableworse}
\textsc{cdt}           & $-0.0961$ & $1/0/19$ & $0.0001$  \\
\rowcolor{tableworse}
\textsc{qdt}           & $-0.1291$ & $1/0/19$ & $0.0001$  \\
\bottomrule
\end{tabular}
\hspace{1em}%
\renewcommand{\arraystretch}{1.0}
\begin{tabular}{@{}rrrr}
\toprule
\multicolumn{4}{c}{AUPR-score: ablations ($\uparrow$)} \\
\midrule
& $\Delta$(vs.\texttt{raw}) & $w/t/l$ & $p$-value \\
\midrule
\textsc{hndt}     & $+0.0218$ & $13/0/7$ & $0.0533$  \\
\textsc{mlp}         & $+0.0187$ & $17/0/3$ & $0.0533$ \\
\rowcolor{tablebetter}
\textsc{imn}         & $+0.0175$ & $19/0/1$ & $0.0028$ \\
\rowcolor{tablebetter}
\textsc{tabresnet}         & $+0.0118$ & $17/0/3$ & $0.0110$ \\
\midrule
& $\Delta$(vs.\textsc{hndt}) & $w/t/l$ & $p$-value \\
\midrule
 \textsc{hndt}-$J$ & $+0.0027$ & $13/0/7$ & $0.6976$  \\
 \textsc{hndt}-$\beta$
& $+0.0010$ & $10/0/10$ & $0.8695$ \\
  \textsc{hndt}-$\mathit{\Pi}$
 & $-0.0111$ & $7/0/13$ & $0.4609$ \\
 
\toprule
\multicolumn{4}{c}{explanation conciseness ($\downarrow$)} \\
\midrule

\rowcolor{tablebetter}
\textsc{cdt}      & $-0.5842$ & $18/0/2$ & $0.0001$ \\
\rowcolor{tablebetter}
\textsc{gradtree} & $-0.4166$ & $18/0/2$ & $0.0016$ \\

\textsc{tabnet}   & $-0.0331$ & $11/0/9$ & $1.0000$ \\

\rowcolor{tablegray}
\textsc{hndt}     & $\mathbf{0.7248}$ & & \\

\textsc{imn}      & $+0.0141$ & $7/6/7$ & $1.0000$ \\
\textsc{logreg}   & $+0.1074$ & $6/5/9$ & $0.8436$ \\
\textsc{dndt}     & $+0.1133$ & $4/5/11$ & $0.1143$ \\

\rowcolor{tableworse}
\textsc{ebm}      & $+1.8666$ & $0/2/18$ & $0.0001$ \\

\bottomrule
\end{tabular}

\end{table}

\subsection{Predictive Performance and Computational Trade-offs}

Our first objective is to understand whether \textsc{hndt} outperforms interpretable white-box models while remaining competitive with state-of-the-art black-box approaches. 
Predictive performance is evaluated using AUPR-score (referred to positive class for binary tasks, macro-averaged for multi-class tasks), whereas 
interpretability is assessed through a normalized measure of \emph{conciseness}, which serves as a proxy for explanation complexity. Higher conciseness values indicate greater feature usage in explanations and thus 
larger explanations
(lower is better).
In line with the 
literature~\citep{ridgeway2013pitfalls, nauta2023xai, guidotti2021evaluating}, 
conciseness is computed only for interpretable-by-design models that
provide axis-aligned explanations in the input feature space
(including one-hot-encoded features), or extensions  accounting
for explicit pairwise feature interactions, as in \textsc{ebm}.
For feature-importance methods, e.g., \textsc{logreg}, \textsc{imn}, \textsc{ebm}, \textsc{tabnet}, as the number of exactly non-zero importance scores, and for axis-aligned rule-based methods, e.g., \textsc{cdt}, \textsc{gradtree}, \textsc{dndt}, as the number of features used in the decision rules. 
In both cases, values are normalized by the total number of features $m$, and may exceed one if 
importance scores include
interactions among features (such as in \textsc{ebm}). Then, final scores are averaged over test queries.
For \textsc{hndt} and \textsc{dndt}, we simplify rules by removing conditions on variables with zero empirical branch entropy in the training data, following Appendix~\ref{app:data}.

Table~\ref{tab:aucpr_ranks} compares methods and ablation variants
in terms of macro AUPR and explanation conciseness, using a
reference-based adaptation of the Multiple Comparison Matrix
(MCM)~\citep{ismail2023mcm}. It reports mean paired differences
$\Delta$, win/tie/loss counts ($w/t/l$), and two-sided Wilcoxon
signed-rank test $p$-values across datasets. Holm correction is
applied separately within the four comparison blocks described
in the caption.
Unless otherwise stated, all backbones use PLE for numerical
inputs. 
To assess the contributions of PLE, we consider \texttt{raw} variants that
operate directly on standardized numerical features.
To assess the contributions of instance-dependent components and Jacobian regularization, we consider three
ablations of \textsc{hndt}: \textsc{hndt}-$\beta$, with global thresholds
($\lambda_\beta{=}\infty$);
\textsc{hndt}-$\mathit{\Pi}$, with global class-scores
($\lambda_\mathit{\Pi}{=}\infty$);
\textsc{hndt}-$J$, without Jacobian regularization
($\lambda_\beta{=}\lambda_\mathit{\Pi}{=}0$).
Here, $\lambda{=}\infty$ replaces the corresponding HN with
input-independent, trainable parameters; any remaining Jacobian
coefficient is tuned. The fully global counterpart, \textsc{dndt}
($\lambda_\beta{=}\lambda_\Pi{=}\infty$), is already included
among the benchmark competitors.

\begin{figure}[t]
    \centering
  \includegraphics[trim={0 0 0 0}, clip, height=0.35\textwidth]{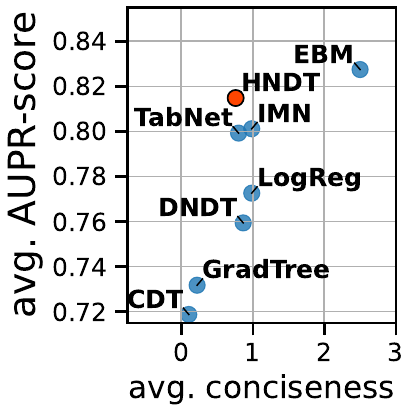}\hfill
  \includegraphics[trim={18mm 0 0 0}, clip, height=0.35\textwidth]{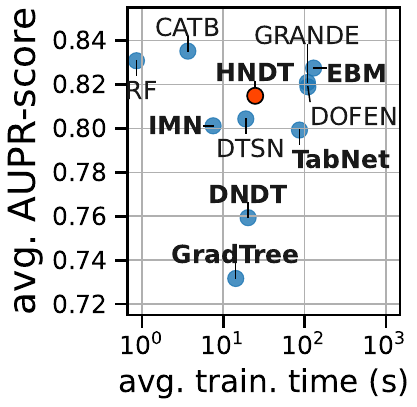}\hfill
  \includegraphics[trim={18mm 0 0 0}, clip, height=0.35\textwidth]{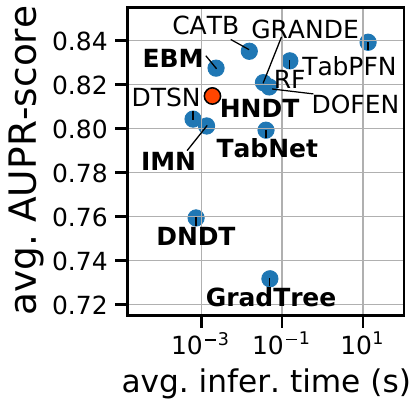}
    
    \caption{Average predictive performance in terms of AUPR-score  vs. 
    rule conciseness and training/inference time. Best models to the upper-left. In bold, interpretable models with axis-aligned explanations.
    }
    \label{fig:runtime_scatter}
\end{figure}

In predictive performance (left), \textsc{hndt} ranks eighth among
the seventeen methods, with a mean macro AUPR of $0.8148$.
It significantly outperforms conventional interpretable models
(\textsc{logreg}, \textsc{cdt}, and \textsc{qdt}) and
gradient-based tree models (\textsc{dndt}, and \textsc{gradtree}).
Differences from \textsc{rf}, \textsc{ebm}, \textsc{tabnet},
and the remaining neural baselines are not statistically significant. Only \textsc{tabpfn} and
\textsc{catb} significantly outperform \textsc{hndt}.
Table~\ref{tab:aucpr_ranks} (top-right) highlights the contribution of numerical embeddings
and the effects of parameter sharing
and regularization. Each variant is independently tuned over the same subset of hyperparameters shared with the corresponding full HN model.
PLE increases mean AUPR for all four architectures relative
to their respective \texttt{raw} variants. The differences are
significant for \textsc{imn} and \textsc{tabresnet}, while
\textsc{hndt} and \textsc{mlp} achieve positive mean gains of
$0.0218$ and $0.0187$, respectively, with adjusted
$p$-values of $0.0533$.
For the regularization ablations, neither removing the Jacobian
penalties nor making only thresholds or leaf parameters globally
shared yields a statistically significant difference from
\textsc{hndt}. 
For explanation conciseness (bottom-right), \textsc{hndt} ranks
fourth among the eight interpretable-by-design methods, with a mean
score of $0.7248$. Decision trees \textsc{cdt} and \textsc{gradtree} provide significantly more concise rules. Differences with feature-importance methods \textsc{imn}, \textsc{tabnet},
and \textsc{logreg}, and with \textsc{dndt}, are not statistically significant, while
\textsc{ebm} is significantly less concise.

\begin{figure}[t]
    \centering
    \includegraphics[width=\textwidth]{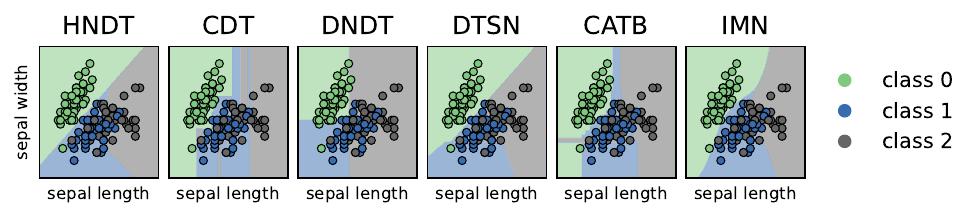}\\
    \includegraphics[trim={0 0 0 7mm}, clip, width=\textwidth]{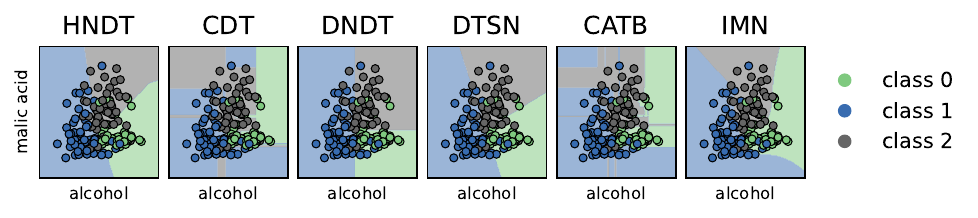}
    \includegraphics[trim={0 0 0 7mm}, clip, width=\textwidth]{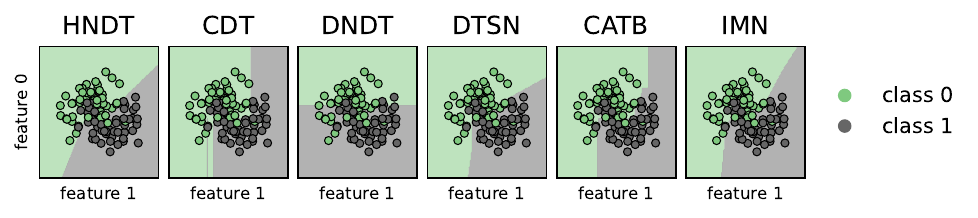}
    \caption
    {Decision regions learned by \textsc{hndt} and selected
    baselines on \texttt{iris} (top), \texttt{wine} (middle), and
    \texttt{moons} (bottom). All models are trained using only the
    two displayed features. Background colors
    indicate predicted classes; marker colors indicate observed
    class labels.}
\label{fig:decision_boundaries}
\end{figure}

Figure~\ref{fig:runtime_scatter} further illustrates the trade-offs between predictive performance, explanation conciseness, and computational costs. The left panel shows that \textsc{hndt} provides a favorable balance between accuracy and explanation size. \textsc{imn} and \textsc{tabnet} exhibit competitive conciseness, despite structural differences in their explanation format. 
Moreover, \textsc{hndt} approaches the predictive performance of \textsc{ebm} while producing substantially more concise explanations.
The center panel shows that the training costs of \textsc{hndt} are comparable to recent differentiable tree approaches, including \textsc{dtsn} and \textsc{gradtree}, 
while remaining considerably lower than those of computationally demanding alternatives, such as \textsc{tabnet}, \textsc{grande}, \textsc{dofen}, and \textsc{ebm}. Here, training costs refer to the average time needed to execute the \texttt{fit}() function.
For \textsc{tabpfn}, we do not report training times, as its fitting procedure is structurally different and therefore not directly comparable with the other methods.
Finally, the right panel highlights inference efficiency, measured as the average time needed to execute the \texttt{predict}() function for an individual instance. 
\textsc{hndt} achieves an average prediction time across datasets of
approximately $2\,\mathrm{ms}$, including tree generation and evaluation.
In particular, it outperforms tree-ensemble methods such as \textsc{rf}, \textsc{grande}, and \textsc{catb} in inference speed, while being several orders of magnitude faster than computationally intensive approaches such as \textsc{tabpfn}. Because methods run on different devices (CPU or GPU) and rely on
libraries with varying degrees of maturity and optimization, the previous runtime comparison reflects practical efficiency for end users
rather than intrinsic algorithmic efficiency.
Appendix~\ref{app:more} reports macro F1-scores,  runtime costs across HPO trials, the execution device used for each method, and additional ablation results.

Figure~\ref{fig:decision_boundaries} complements the quantitative comparison by visualizing decision boundaries on three illustrative toy datasets\footnote{\url{https://scikit-learn.org/stable/api/sklearn.datasets.html}}. 
\textsc{hndt} learns oblique and curved boundaries resembling those
of oblique differentiable trees (\textsc{dtsn}) and instance-specific
neural models (\textsc{imn}). The comparison with \textsc{dndt}
highlights the flexibility introduced by instance-dependent tree
parameters generated by the HNs. 
Consequently, although each generated tree uses
axis-aligned splits, the full predictor can produce non-axis-aligned
boundaries while retaining explicit axis-aligned rules for
individual predictions.

\lstset{
  basicstyle=\ttfamily\fontsize{5.0}{4.0}\selectfont,
  columns=fullflexible,
  keepspaces=true,
  showstringspaces=false,
  mathescape=true,
  xleftmargin=1.2mm,
  frame=single,
  framerule=1.2pt,
  framesep=0.5mm,
  rulecolor=\color{black!20},
  backgroundcolor=\color{white!2},
  aboveskip=0mm,
  belowskip=0mm,
  lineskip=1pt,
  emph={IF,AND,THEN},
  emphstyle=\bfseries\color{blue!70!black},
  morekeywords={CDT,\textsc{hndt}},
  keywordstyle=\bfseries\color{violet!70!black},
  commentstyle=\itshape\color{black!60},
  linewidth=\linewidth
}

\begin{figure}[h]
 
    \centering
    \scriptsize
    {\ttfamily
    \setlength{\tabcolsep}{0.5mm}
    \begin{tabular}{ccccccccc}
    \toprule

      & \makecell{Pregnancies}	& \makecell{Glucose}	& \makecell{Blood\\Pressure}	& \makecell{Skin\\Thickness}	& \makecell{Insulin}	& \makecell{BMI}	& \makecell{Pedigree}	& \makecell{Age} \\

    \midrule
    $\mathbf{x}_1$ & 
    3 & 132 & 80 & 0 & 0 & 34.4 & 0.402 & 44 \\
    $\mathbf{x}_2$ & 
    1 & 173 & 74 & 0 & 0 & 36.8 & 0.088 & 38  \\
    \bottomrule
    \end{tabular}
    }
    \begin{center}
    
    \begin{minipage}{0.25\columnwidth}
\begin{lstlisting}[numbers=none, basicstyle=\ttfamily]
CDT $\mathbf{x}_1$ and $\mathbf{x}_2$

IF Glucose $>$ 127.50
AND BMI $>$ 31.45
AND Insulin $\leq$ 38.19
AND Age $>$ 35.00

THEN Has Diabetes
\end{lstlisting}

\end{minipage}
\hspace{0.025\linewidth}
\begin{minipage}{0.3\columnwidth}
\begin{lstlisting}[numbers=none, basicstyle=\ttfamily]
HNDT $\mathbf{x}_1$

IF   Pregnancies $\leq$ 4.55
AND  BloodPressure $>$ 75.05
AND  SkinThickness $\leq$ 15.83
AND  Insulin $\leq$ 38.29
AND  BMI $>$ 29.28
AND  Pedigree $\leq$ 0.526
AND  Age $>$ 36.21

THEN Has Diabetes
\end{lstlisting}
\end{minipage}
\hspace{0.025\linewidth}
\begin{minipage}{0.3\columnwidth}
\begin{lstlisting}[numbers=none, basicstyle=\ttfamily]
HNDT $\mathbf{x}_2$

IF   Pregnancies $\leq$ 4.57
AND  BloodPressure $\leq$ 75.07
AND  SkinThickness $\leq$ 15.84
AND  Insulin $\leq$ 38.19
AND  BMI $>$ 29.29
AND  Pedigree $\leq$ 0.526
AND  Age $>$ 36.19

THEN Has Diabetes
\end{lstlisting}
\end{minipage}

\end{center}
    \caption{Example of two similar \texttt{diabetes} instances (top) and their decision rules (bottom). This example illustrates properties of the model's predictive rules, without attributing clinical significance to the learned conditions.}
    \label{fig:rule_examples}
\end{figure}

\subsection{Local Stability and Consistency of Decision Rules}
\label{sec:stability}

A key strength of \textsc{hndt} is that it generates input-specific trees, allowing explanations to adapt to individual instances while retaining similar decision thresholds across nearby inputs.
As a qualitative example, 
Figure~\ref{fig:rule_examples} illustrates this behavior for two nearest-neighbor instances from the \texttt{diabetes} dataset receiving the same prediction. 
\textsc{cdt} imposes the same
rule because both instances traverse the same global tree and reach the same leaf. Instead,
the 
separately
generated \textsc{hndt} rules are 
highly similar, sharing 
the same constrained features and nearly identical thresholds, but differ in the direction of the \texttt{BloodPressure} condition: $>75.05$ for $\mathbf{x}_1$ and $\leq75.07$ for $\mathbf{x}_2$, whose blood pressure values are $80$ and $74$, respectively.
This distinction illustrates how similar rule structures and thresholds can coexist with different regions of applicability. Each \textsc{hndt} rule covers its own instance but excludes the other, despite their shared prediction. Thus, local coherence does not require identical rules or complete neighborhood coverage. 
This example motivates two complementary aspects of local rule behavior: \emph{stability}, describing how rules vary across nearby instances, and \emph{consistency}, describing where each rule applies and how faithfully it reflects the 
predictions.

Following~\citet{piaggesi2025illume}, 
we quantify \emph{rule stability} between two neighboring rules $\mathcal{R}_{\mathbf{x}}$ and $\mathcal{R}_{\mathbf{u}}$ 
as the similarity of their feature bounds.
Specifically, we compare bounds associated with the same feature and direction (lower or upper) where both are finite.
Using the previously defined lower and upper bounds
$v^{(-)}_{j,\mathbf{x}}$ and $v^{(+)}_{j,\mathbf{x}}$ induced
by $\mathcal{R}_{\mathbf{x}}$,
with missing bounds represented by $-\infty$ and $+\infty$
respectively, we then define pairwise rule similarity as
\begin{equation*}
\operatorname{sim}(\mathcal{R}_{\mathbf{x}},
\mathcal{R}_{\mathbf{u}})
=
\frac{1}{m_{\mathbf{x},\mathbf{u}}}
\sum_{j=1}^{m}
\sum_{s\in\{-,+\}}
\phi(v^{(s)}_{j,\mathbf{x}},
     v^{(s)}_{j,\mathbf{u}}), \quad \quad
     \phi(a,b) =
\begin{cases}
(1+|a{-}b|)^{-1} & a,b\text{ finite}\\
0 & \text{otherwise}
\end{cases}
\end{equation*}
where 
$m_{\mathbf{x},\mathbf{u}}$ is the number of finite bound comparisons (we set $\operatorname{sim}(\mathcal{R}_{\mathbf{x}}, \mathcal{R}_{\mathbf{u}})=0$ if $m_{\mathbf{x},\mathbf{u}}{=}0$),
 and $\phi(\cdot, \cdot)$ is the contribution of each pair of thresholds. 
 We characterize stability through the average and standard deviation of $\operatorname{sim}(\mathcal{R}_{\mathbf{x}}, \mathcal{R}_{\mathbf{u}})$ over neighboring instances $\mathbf{u} \in \mathcal{N}_K^=(\mathbf{x}) \subseteq \mathcal{N}_K(\mathbf{x})$, where
$\mathcal{N}_K^=(\mathbf{x}) =
\{\mathbf{u}\in\mathcal{N}_K(\mathbf{x}):
\hat{k}(\mathbf{u})=\hat{k}(\mathbf{x})\}$
is the subset of $K$-nearest-neighbors ($K$-NNs) $\mathcal{N}_K(\mathbf{x})$ sharing the same predicted class (in our analyses, $\mathcal{N}_K(\mathbf{x})$ does not include $\mathbf{x}$). The average measures how similar neighboring explanations are (higher is better), while the standard deviation measures how uniformly this similarity is maintained across neighbors (lower is better). We compute the average for queries with at least one of the \(K\)-NNs sharing the query’s predicted class, and the standard deviation for queries with at least two such neighbors. High average similarity together with low dispersion indicates locally stable explanations. 
On the other hand, 
we assess \emph{rule consistency} as the extent
to which a rule generalizes within the local neighborhood.
To this end, we measure local rule precision and
coverage~\citep{ribeiro2018anchors} as
\begin{align*}
\operatorname{prc}_K(\mathcal{R}_{\mathbf{x}})
=
\frac{
\sum_{\mathbf{u}\in\mathcal{N}_K(\mathbf{x})}
\mathbf{1}\{\mathbf{u}\in\mathcal{R}_{\mathbf{x}}\}
\mathbf{1}\{\hat{k}(\mathbf{u})=\hat{k}(\mathbf{x})\}
}{
\sum_{\mathbf{u}\in\mathcal{N}_K(\mathbf{x})}
\mathbf{1}\{\mathbf{u}\in\mathcal{R}_{\mathbf{x}}\}
}, \quad
\operatorname{cov}_K(\mathcal{R}_{\mathbf{x}})
&=
\frac{1}{K}
\sum_{\mathbf{u}\in\mathcal{N}_K(\mathbf{x})}
\mathbf{1}\{\mathbf{u}\in\mathcal{R}_{\mathbf{x}}\}, 
\end{align*}
where $\mathbf{1}\{\mathbf{u}\in\mathcal{R}_{\mathbf{x}}\}$
indicate whether $\mathbf{u}$ satisfies the rule associated
with $\mathbf{x}$.
Thus, coverage quantifies the fraction of neighbors satisfying
the rule, whereas precision measures the fraction of
covered neighbors\footnote{Local rule precision equals predicted-class agreement between the full
predictor $F$ and the instance-specific tree predictor $f(\cdot;\mathcal{T}(\mathbf{x}))$,
restricted to neighbors satisfying the active rule $\mathcal{R}_{\mathbf{x}}$, as long as  $\mathcal{T}(\mathbf{x})$  assigns to all covered neighbors
the same class indicated by $\mathcal{R}_{\mathbf{x}}$. This equivalence connects the metric to the local agreement perspective discussed in Section~\ref{sec:trees_learning}. A formal proof is provided in Appendix~\ref{app:theorems}.}
sharing the prediction of $\mathbf{x}$ (for both, higher is better).
Nearest neighbors are computed in the input feature space using a mixed-type distance defined as a convex combination of numerical and categorical distances~\citep{mccane2008distance}. 
All explanation metrics use entropy-pruned rules and hard routing, evaluated on the same test queries and neighborhoods across configurations. Precision is averaged over queries having at least one covered neighbor; coverage is evaluated over all queries.

\begin{figure}[t]
    \centering
    \includegraphics[trim={0 8mm 7mm 0}, clip, width=0.48\columnwidth]{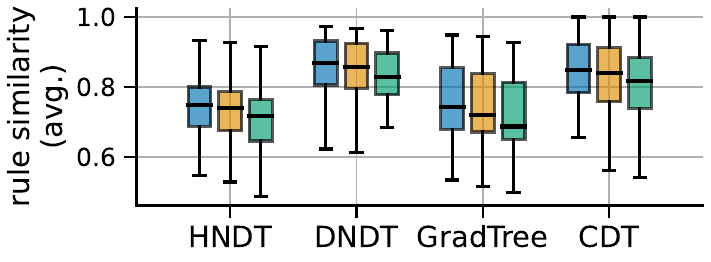} 
    \hfill
    \includegraphics[trim={0 8mm 8mm 0}, clip, width=0.48\columnwidth]{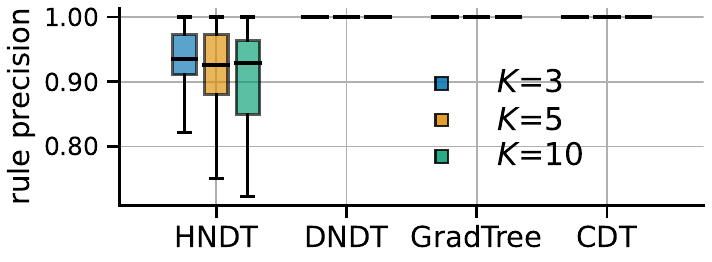}
    \includegraphics[trim={0 0 6mm 0}, clip, width=0.48\columnwidth]{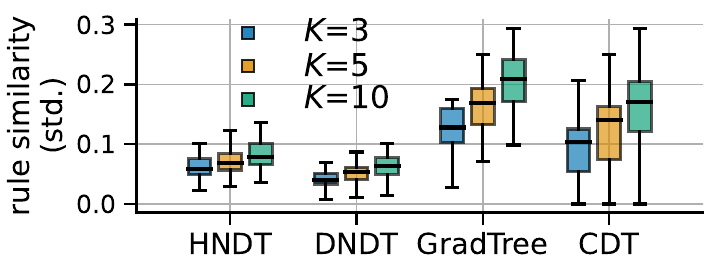} 
    \hfill
    \includegraphics[trim={0 0 8mm 0}, clip, width=0.48\columnwidth]{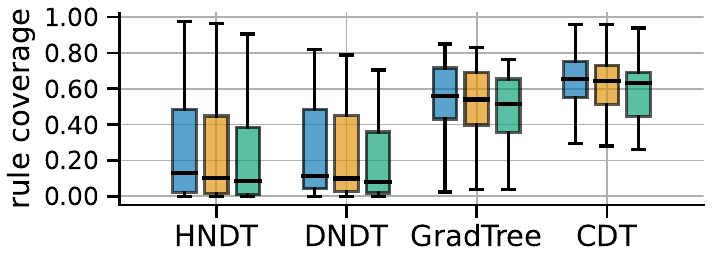}
    \caption{Local stability and 
    consistency
    of decision rules across datasets. Left:  rule similarity averages ($\uparrow$) and standard deviations ($\downarrow$) within neighboring instances. Right: rule precision and coverage within the same neighborhoods ($\uparrow$ for both).} 
    \label{fig:rules_stability}
\end{figure}

Figure~\ref{fig:rules_stability} (Top left) reports the mean rule similarity within $K$-NNs. \textsc{hndt} achieves values comparable to \textsc{gradtree}, indicating a similar degree of agreement between explanations for nearby instances despite generating an input-specific tree. \textsc{cdt} and \textsc{dndt} exhibit higher mean similarity, consistent with their shared tree structure: instances assigned to the same leaf receive identical rules, although explanations can differ across split boundaries.
Figure~\ref{fig:rules_stability} (Bottom left) reports the standard deviation of rule similarity within each neighborhood. Both \textsc{hndt} and \textsc{dndt} have substantially lower dispersion than \textsc{gradtree} and \textsc{cdt} across neighborhood sizes, indicating more uniform similarity between local explanations. Collectively, these results suggest that \textsc{hndt} maintains local stability while retaining the flexibility to tailor explanations to individual instances.
Figure~\ref{fig:rules_stability} (Top right) reports rule precision within $K$-NNs, measuring agreement with the model's predictions among instances satisfying a rule.
Global trees \textsc{cdt}, \textsc{dndt}, and \textsc{gradtree} achieve precision one across the evaluated
neighborhoods.
For \textsc{hndt}, input-specific trees provide no general guarantee of perfect rule precision, anyway empirical precision remains very high, with median values greater than $0.9$ across neighborhood sizes.
Despite increasing variability with $K$, these results support strong local consistency among covered neighbors, but should not be read as a guarantee of fidelity, since nearby instances often share the same prediction regardless of the rule and a non-negligible proportion of queries have zero local coverage (see Table~\ref{tab:pruning-median-combined}).
Figure~\ref{fig:rules_stability} (Bottom right) reports the proportion of neighboring instances satisfying each rule. 
\textsc{hndt} achieves median coverage comparable to \textsc{dndt} and lower than \textsc{gradtree} and \textsc{cdt}, generally decreasing as $K$ increases.
Queries without covered neighbors and covered neighbors newly admitted by pruning are reported in Table~\ref{tab:pruning-median-combined}, showing that pruning has rare and negligible effects on rule-based metrics.

\subsection{Sensitivity to Smoothness Regularization}
\label{sec:sensitivity}

\begin{figure}[t]
    \centering
    \includegraphics[height=0.3\columnwidth]{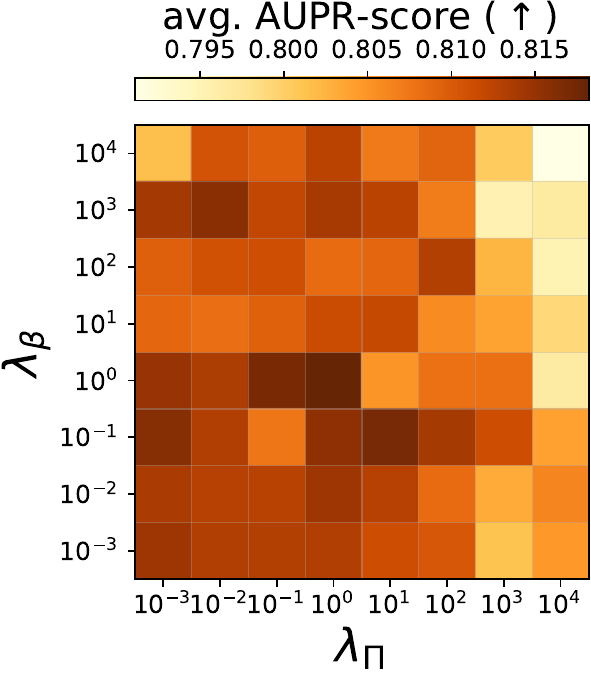}%
    \hfill
    \includegraphics[trim={9mm 0 0 0}, clip,height=0.3\columnwidth]{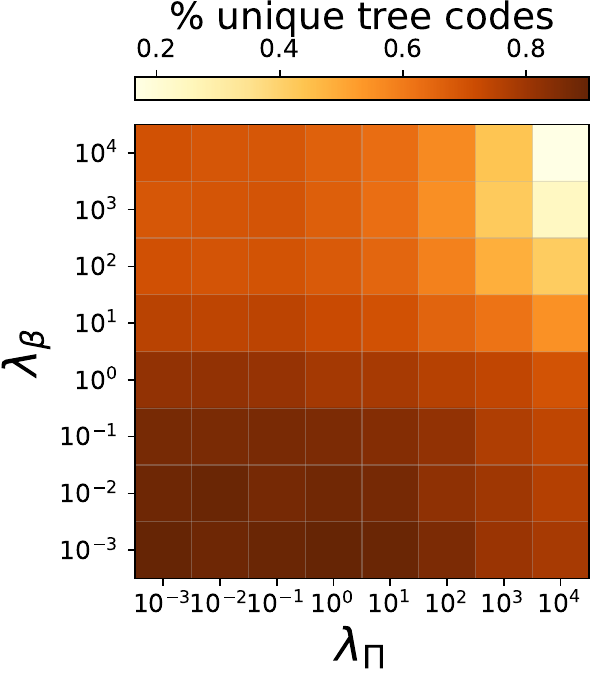}%
    \hfill
    \includegraphics[trim={9mm 0 0 0}, clip,height=0.3\columnwidth]{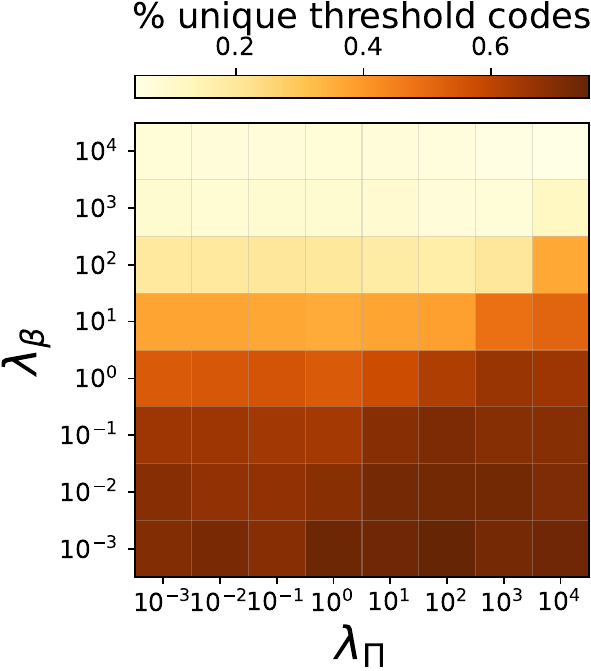}
    \hfill
    \includegraphics[trim={9mm 0 0 0}, clip,height=0.3\columnwidth]{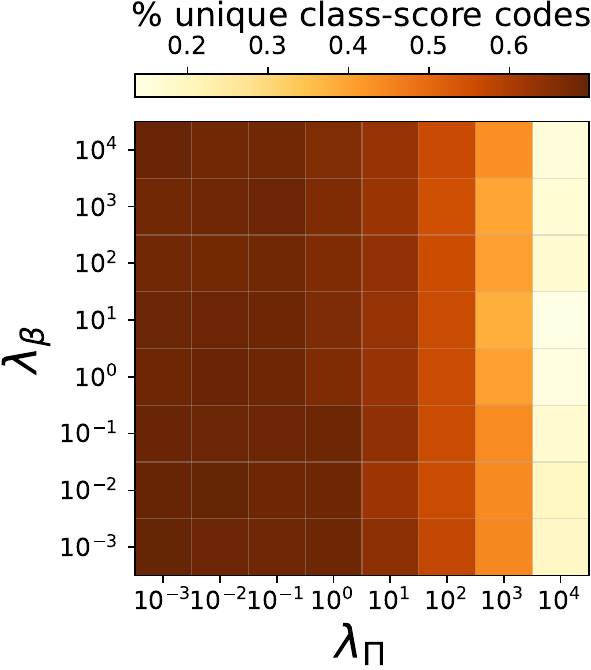}%
    \caption{
    Average predictive performance and variability of parameter codes over datasets and across regularization strengths $\lambda_\beta$ and $\lambda_{\mathit{\Pi}}$. From left to right: AUPR test scores, fraction of distinct quantized trees, threshold code, and class-score parameter codes. Arrows indicate the preferred direction where applicable; darker colors indicate larger values.
    }
    \label{fig:tree_sensitivity_optuna}
\end{figure}

\begin{figure}[t]
    \centering
    \includegraphics[height=0.29\columnwidth]{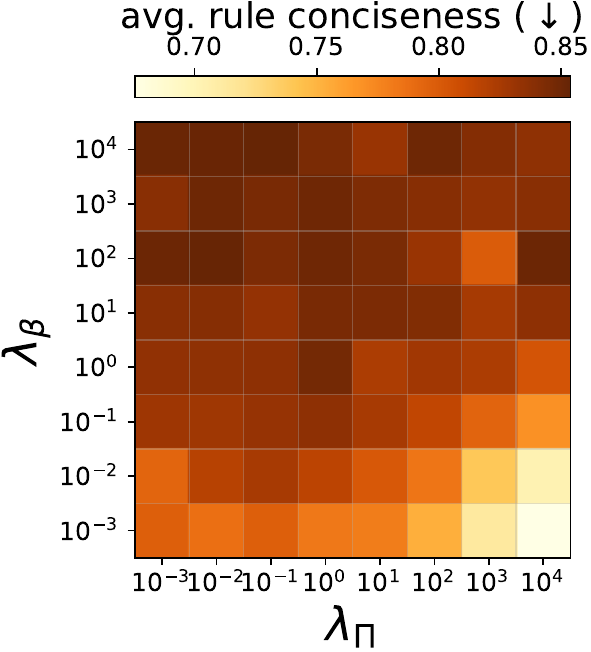}
    \hfill
    \includegraphics[trim={9mm 0 0 0}, clip,height=0.29\columnwidth]{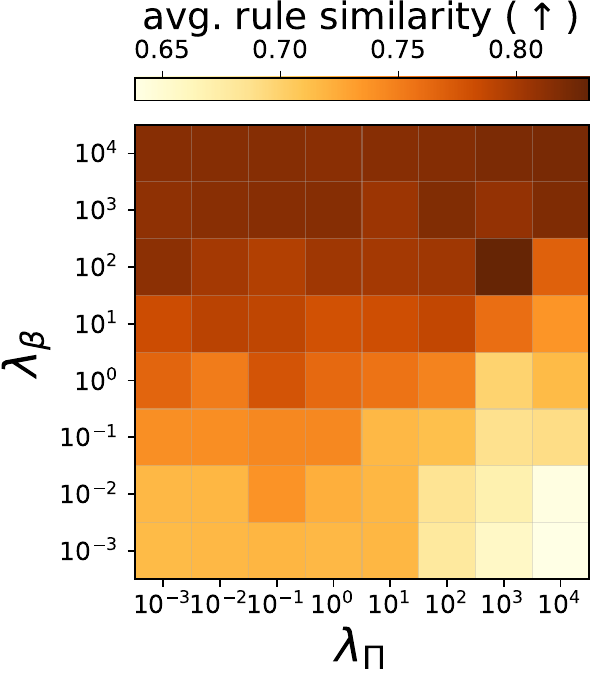}
    \hfill
    \includegraphics[trim={9mm 0 0 0}, clip,height=0.29\columnwidth]{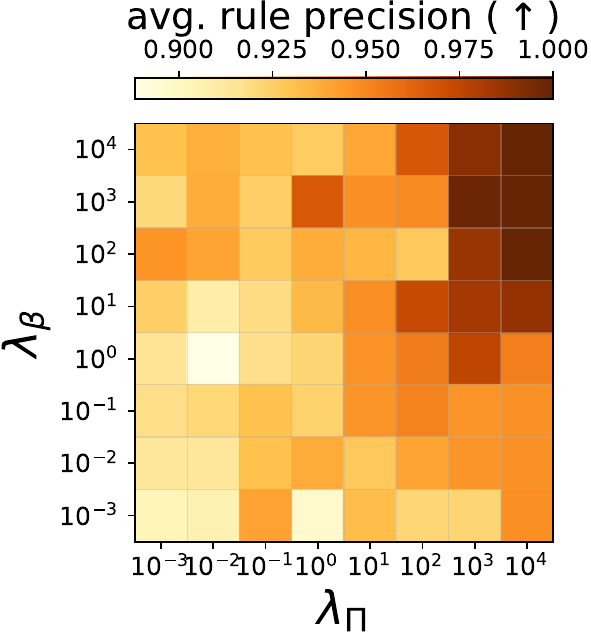}%
    \hfill
    \includegraphics[trim={9mm 0 0 0}, clip,height=0.29\columnwidth]{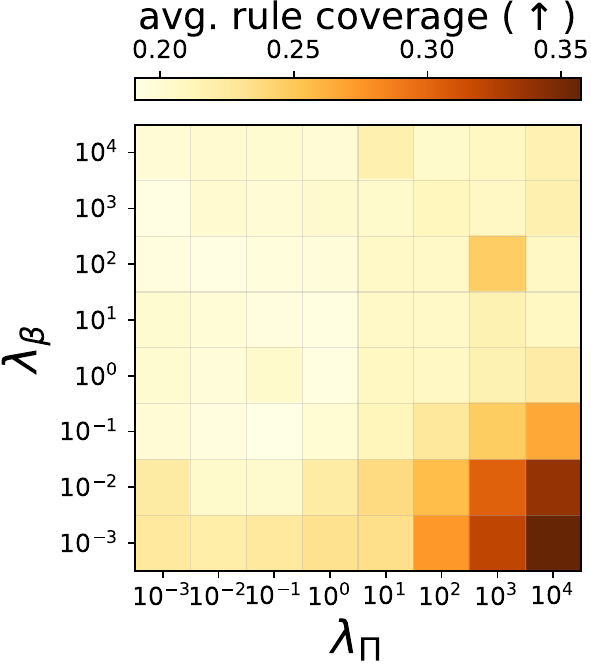}
    \caption{Variability of decision rule average metrics over datasets and across regularization strengths $\lambda_\beta$ and $\lambda_{\mathit{\Pi}}$, with neighborhoods size $K=5$. From left to right: rule conciseness, similarity, precision, and coverage. Arrows indicate the preferred direction where applicable; darker colors indicate larger values.
    }
    \label{fig:rule_sensitivity_optuna}
\end{figure}

To analyze the effect of Jacobian regularization on the diversity of instance-specific trees and their associated rules, 
we train \textsc{hndt} 
using the hyperparameters selected by Optuna for each dataset, varying only the regularization strengths $\lambda_\beta$ and $\lambda_{\mathit{\Pi}}$ while holding all other hyperparameters and data partitions fixed.
We examine Jacobian regularization at two complementary levels. At the parameter level, we quantify tree diversity by counting distinct quantized representations of the generated parameters, $\langle \boldsymbol{\beta}(\mathbf{x}), \boldsymbol{\mathit{\Pi}}(\mathbf{x}) \rangle$. At the rule level, we evaluate similarity, precision, and coverage directly on the generated rules, without quantization. Together, these analyses show how regularization controls instance-specific variability and how this translates into changes in the properties of the resulting rules.

We discretize $\boldsymbol{\beta}(\mathbf{x})$ and $\boldsymbol{\mathit{\Pi}}(\mathbf{x})$ separately using product quantization~\citep{jegou2011product}. 
Each representation is partitioned into $m$ feature-associated parameter blocks, defining
one-dimensional subspaces for $\boldsymbol{\beta}(\mathbf{x})$, and $2c$-dimensional subspaces for $\boldsymbol{\mathit{\Pi}}(\mathbf{x})$. 
Within each dataset, we pool the parameter blocks across test instances and regularization settings and fit $k$-means clustering separately in each subspace. The resulting centroids are shared across regularization settings, providing a common quantization reference for comparing tree diversity. Each block is then replaced by the index of its closest centroid: a scalar centroid for $\boldsymbol{\beta}$ and a $2c$-dimensional centroid for $\boldsymbol{\mathit{\Pi}}$. The feature-associated partition assigns one centroid index per feature to each representation, yielding equal code lengths despite their different underlying dimensions. With $m$ subspaces per representation, this produces two discrete codes $\mathbf{q}^{(k)}_{{\beta}(\mathbf{x})}, \mathbf{q}^{(k)}_{{\mathit{\Pi}}(\mathbf{x})} \in \{0,\ldots,k{-}1\}^m$ with the same dimensionality ($\log_2(k)$ bits per parameter block). 
Concatenating these codes produces a tree code with $2m$ entries $\mathbf{q}^{(k)}_{\mathcal{T}(\mathbf{x})}=\langle\mathbf{q}^{(k)}_{{\beta}(\mathbf{x})}, \mathbf{q}^{(k)}_{{\mathit{\Pi}}(\mathbf{x})}\rangle$. 
We treat trees with identical concatenated codes as equivalent at
the chosen quantization resolution. For each regularization setting, we measure
the fraction of distinct codes at resolution $k$ as
\(
\frac{
\left|\left\{
\mathbf{q}^{(k)}(\mathbf{x})
:\mathbf{x}\in X_{\mathrm{test}}
\right\}\right|
}{
|X_{\mathrm{test}}|
},
\)
where $\mathbf{q}^{(k)}(\mathbf{x})$ denotes the code for the full
tree $\mathcal{T}(\mathbf{x})$, its thresholds $\boldsymbol{\beta}(\mathbf{x})$, or its leaf
parameters $\boldsymbol{\mathit{\Pi}}(\mathbf{x})$, obtained using $k$
centroids per subspace. The numerator counts unique codes within
each regularization setting, using codebooks shared across settings.
This analysis measures parameter-level diversity rather than functional diversity: it does not explicitly account for prediction-preserving
invariances arising from different leaf class-score vectors yielding
the same class under the arg-max operation.
We report here results for $k{=}8$; Appendix~\ref{app:more} confirms that
the observed trends are consistent across other choices of $k$.

Figure~\ref{fig:tree_sensitivity_optuna} reports test-set AUPR and the fractions of distinct tree, threshold, and class-score parameter codes across regularization settings. We recall that when $\lambda_\beta=\lambda_{\mathit{\Pi}}=0$, \textsc{hndt} learns unregularized trees, whereas increasing these coefficients progressively penalizes input-dependent variations in the generated parameters. Overall, Jacobian regularization appears to have a limited effect on predictive performance, with no consistent trend across regularization strengths, suggesting that dataset-specific hyperparameters may have a greater influence on accuracy. By contrast, weaker regularization yields a larger fraction of distinct tree codes, while the largest reduction occurs when both coefficients are high. The separate parameter codes show complementary effects: 
increasing $\lambda_\beta$ primarily reduces threshold diversity, while increasing $\lambda_{\mathit{\Pi}}$ primarily reduces class-score diversity. Consequently, strong regularization of only one component can leave substantial tree diversity. 
These results indicate that the two penalties control complementary sources of instance-specific variation, with their joint application producing the greatest reduction in overall tree diversity.

Figure~\ref{fig:rule_sensitivity_optuna} complements the parameter-code analysis by evaluating conciseness, similarity, precision, and coverage directly on the generated rules. Increasing $\lambda_\beta$ generally increases similarity but reduces conciseness and coverage. Increasing $\lambda_{\mathit{\Pi}}$, in contrast, 
affects rule-based metrics with strength depending on the regularization threshold. 
When $\lambda_\beta$ is small, stronger class-score regularization reduces rule similarity while increasing coverage and conciseness, with a modest effect on precision. When $\lambda_\beta$ is large, conciseness, similarity, and coverage remain relatively stable, while precision generally increases. 
Precision remains high across the explored settings, ranging from approximately $0.9$ to $1.0$, whereas similarity and coverage exhibit greater variation. Overall, strong joint regularization favors more similar and precise rules, whereas strong class-score regularization combined with weak threshold regularization produces the most concise rules and the broadest coverage, at the cost of lower similarity and slightly lower precision.

\subsection{Effects of Numerical Embeddings and Sub-path Lengths}
\label{sec:scalability}

We investigate the effects of numerical embeddings and the sub-path length $p$ on predictive performance,
computational cost, and rule properties of \textsc{hndt}. Specifically, we compare piecewise linear embeddings (\texttt{ple}) with standardized numerical features without embeddings (\texttt{raw})
as input to the MLP backbone. For each representation, we test $p\in\{1,3,5,7\}$, reusing dataset-specific hyperparameters from separate Optuna searches with $\lambda_\beta=\lambda_{\mathit{\Pi}}=0$ and $p=1$. All other hyperparameters and data partitions remain fixed. This excludes
the computational overhead of Jacobian regularization and assesses
the trade-offs associated with the backbone computations and sub-path encoding.
We set the maximum sub-path length to $p=7$ because the smallest feature spaces among the evaluated datasets contain seven features, ensuring that all tested values of $p$ are not saturated across datasets.
Preprocessed features are ordered with numerical variables first, followed by one-hot-encoded categorical variables. Consecutive sub-paths when $p>1$ are constructed according to this order.

\begin{figure}[t]
    \centering
  \includegraphics[trim={0 0 0 0}, clip, height=0.28\columnwidth]{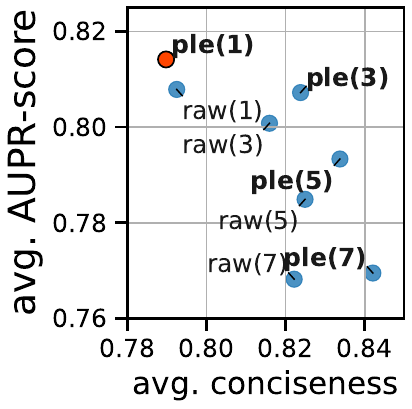}
  \includegraphics[trim={20mm 0 0 0}, clip, height=0.28\columnwidth]{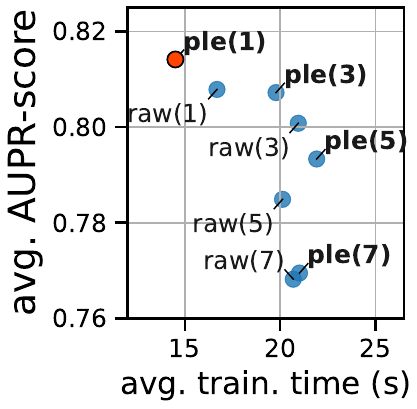}
  \includegraphics[trim={20mm 0 0 0}, clip, height=0.28\columnwidth]{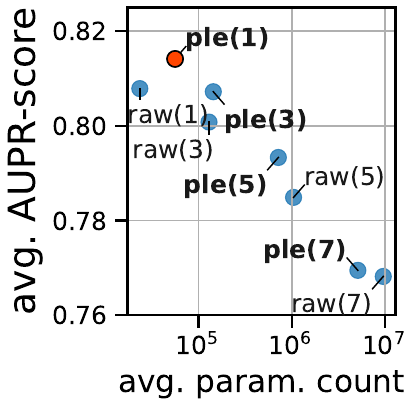}
  \includegraphics[trim={0 0 0 0}, clip, height=0.28\columnwidth]{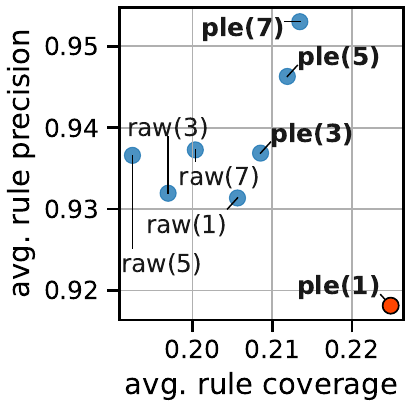}
    
    \caption{Effects of numerical embeddings and sub-path length. From left to right:
AUPR versus rule conciseness, training time, and parameter count (best models to the upper-left); 
rule precision versus coverage with neighborhoods size $K=5$ (best models to the upper-right).
\texttt{ple} and \texttt{raw} denote numerical inputs with and without numerical embeddings, respectively; the number within parenthesis indicates
$p$. The orange point highlights the main configuration with \texttt{ple} and $p=1$.}
\label{fig:subpath_ablation_optuna}
\end{figure}

Figure~\ref{fig:subpath_ablation_optuna} shows that \texttt{ple} achieves higher
average AUPR than \texttt{raw} at every evaluated $p$. Increasing $p$ reduces
predictive performance for both representations, while generally
increasing rule complexity and substantially raising the number
of trainable parameters. This growth is consistent with the $2^p(m-p+1)$ class-score parameter count required by the sub-path encoding, which recovers the exponential leaf-score parameterization of
the original \textsc{dndt} at $p=m$.
Training times are also higher for $p>1$, although not monotonically. At $p=1$ the shorter total
training time observed with \texttt{ple} may reflect earlier stopping.
The rightmost panel of Figure~\ref{fig:subpath_ablation_optuna} shows
modest improvements in local rule fidelity with longer sub-paths
when using \texttt{ple}: precision increases from approximately $0.92$ to $0.95$,
while coverage remains around $0.21$--$0.22$. Variant
\texttt{raw} shows smaller, non-monotonic changes in precision and generally
lower coverage.

Overall, \texttt{ple} with $p=1$ provides the best trade-off, with
the highest average AUPR, the most concise rules, and the shortest
average training time. We therefore use it as the default configuration. Longer sub-paths can improve local rule precision, but may reduce predictive
performance and computational efficiency. 
Appendix~\ref{app:sensitivity} reports repeated sensitivity analyses with \textsc{hndt} trained with a fixed architecture, without tuning hyperparameters for better accuracy. The similar trends suggest that these patterns arise from the proposed architecture and persist independently of hyperparameter optimization.

\section{Conclusion}
\label{sec:conclusion}
We have introduced \textsc{hndt}, a framework that uses hypernetworks to generate instance-specific oblivious trees with human-readable, axis-aligned decision rules. 
A compact sub-path parameterization makes tree generation tractable, while Jacobian regularization controls input-dependent variation in thresholds and class scores.
Experiments show that \textsc{hndt} outperforms conventional interpretable baselines and remains competitive with several neural models, 
although a gap remains to the strongest tabular methods. 
Decision rules achieve high empirical local precision but are generally longer and have lower coverage than those of conventional DTs, highlighting a trade-off between predictive flexibility and explanation simplicity. Moreover, the observed precision does not guarantee agreement with the full predictor over the entire region covered by a rule. The explanations therefore describe local decision behavior rather than providing a global account of the predictor.

These findings support combining neural predictive capacity with explicit local DT rules, and motivate further research on improving their reliability and practical utility.  
Future work will seek to establish formal conditions for rule fidelity to the full predictor and evaluate, through user studies, how these explanations support human decision-making. 
Improving rule coverage and conciseness while preserving fidelity would bring the local explanatory behavior of \textsc{hndt} closer to that of conventional DTs, while extensions to regression and multi-label tasks would broaden the framework's applicability.
Finally, extending the meta-modeling principle of \textsc{hndt} to tabular foundation models is a promising direction, either by integrating modules that generate explicit decision rules into existing architectures or by designing new foundation models around this mechanism, enabling interpretable rule-based predictions across diverse tabular tasks.

\acks{This work is supported by the Italian Project Fondo Italiano per la Scienza FIS00001966 ``MIMOSA'', by the ``TANGO'' project that has received funding from the European Union's Horizon Europe research and innovation program under G.A. 101120763, and by the ``ILLUME-4-Science'' project that has received funding from the European Research Council under G.A. 101286379. 
Authors also acknowledge the European Community Horizon~2020 programme under the funding scheme 
ERC-2018-ADG G.A. 834756 ``XAI: Science and technology for the eXplanation of AI decision making'', and the NextGenerationEU programme under the funding schemes: PNRR-M4C2-Investment 1.3 ``FAIR - Future Artificial Intelligence Research'' - Spoke 1 ``Human-centered AI'' (grant No. PE00000013), and ``SoBigData.it - Strengthening the Italian RI for Social Mining and Big Data Analytics'' (Prot. IR0000013). 
The authors declare no competing interests.}

\bibliography{biblio}

\newpage
\appendix

\setcounter{figure}{0}
\renewcommand{\thefigure}{\Alph{section}\arabic{figure}}

\setcounter{table}{0}
\renewcommand{\thetable}{\Alph{section}\arabic{table}}

\section{Additional Reproducibility Details}
\label{app:data}

\begin{table*}[t]
\centering
\caption{Dataset characteristics: number of instances $n$, number of test queries $n_\mathrm{test}$, number of features $m$, one-hot-encoded categorical features $m_{\text{cat}}$, number of classes $c$, majority and minority class fractions. Counts abbreviated with `k' are approximate.}
\label{tab:datasets_transposed}
\setlength{\tabcolsep}{3pt}
\tiny
\resizebox{\linewidth}{!}{%
\begin{tabular}{l*{20}{l}}
\toprule
&
\rotatebox{90}{\texttt{adult}} &
\rotatebox{90}{\texttt{aids}} &
\rotatebox{90}{\texttt{australian}} &
\rotatebox{90}{\texttt{bank}} &
\rotatebox{90}{\texttt{breast}} &
\rotatebox{90}{\texttt{churn}} &
\rotatebox{90}{\texttt{compas}} &
\rotatebox{90}{\texttt{ctg}} &
\rotatebox{90}{\texttt{diabetes}} &
\rotatebox{90}{\texttt{drybean}} &
\rotatebox{90}{\texttt{ecoli}} &
\rotatebox{90}{\texttt{fico}} &
\rotatebox{90}{\texttt{german}} &
\rotatebox{90}{\texttt{home}} &
\rotatebox{90}{\texttt{ionosphere}} &
\rotatebox{90}{\texttt{sonar}} &
\rotatebox{90}{\texttt{spam}} &
\rotatebox{90}{\texttt{titanic}} &
\rotatebox{90}{\texttt{wine-q}} &
\rotatebox{90}{\texttt{yeast}} \\
\midrule
$n$ &
32k & 2.1k & 690 & 4.1k & 569 & 3.3k & 7.2k & 2.1k & 768 & 14k & 336 & 10k & 1k & 492 & 351 & 208 & 4.6k & 891 & 6.5k & 1.5k \\
$n_\mathrm{test}$ &
6.5k & 428 & 138 & 824 & 114 & 667 & 1.4k & 426 & 154 & 2.7k & 68 & 2.1k & 200 & 99 & 71 & 42 & 921 & 179 & 1.3k & 297 \\
$m$ &
103 & 36 & 46 & 63 & 30 & 71 & 20 & 56 & 8 & 16 & 7 & 23 & 61 & 7 & 34 & 60 & 57 & 9 & 11 & 8 \\
$m_{\text{cat}}$ &
99 & 26 & 40 & 53 & 0 & 55 & 13 & 33 & 0 & 0 & 0 & 0 & 54 & 0 & 0 & 0 & 0 & 5 & 0 & 0 \\
$c$ &
2 & 2 & 2 & 2 & 2 & 2 & 2 & 3 & 2 & 7 & 8 & 2 & 2 & 2 & 2 & 2 & 2 & 2 & 7 & 10 \\
maj(\%) &
.759 & .756 & .555 & .891 & .627 & .855 & .723 & .778 & .651 & .261 & .426 & .522 & .700 & .545 & .641 & .534 & .606 & .616 & .437 & .312 \\
min(\%) &
.241 & .244 & .445 & .109 & .373 & .145 & .277 & .083 & .349 & .038 & .006 & .478 & .300 & .455 & .359 & .466 & .394 & .384 & .001 & .003 \\
\bottomrule
\end{tabular}
}
\end{table*}

Here we provide additional experimental details for reproducibility and supplementary results on rule pruning and computational costs.  
 
\textit{Models.}
We use PyTorch as the main library for our implementation. For competitors, links to reference implementations are given in the footnote\footnote{\textsc{logreg}, \textsc{cdt}, \textsc{rf}: \url{https://scikit-learn.org/}; \textsc{qdt}: \url{https://github.com/neurodata/treeple}; \textsc{dndt}: \url{https://github.com/wOOL/dndt}; \textsc{gradtree}, \textsc{grande}: \url{https://github.com/s-marton/GRANDE/} (we set \texttt{n\_estimators=1} for \textsc{gradtree}); \textsc{dofen}: \url{https://github.com/Sinopac-Digital-Technology-Division/DOFEN}; \textsc{dtsemnet}: \url{https://github.com/CPS-research-group/dtsemnet}; \textsc{catb}: \url{https://catboost.ai/}; \textsc{ebm}: \url{https://interpret.ml/docs/ebm.html}; \textsc{imn}, \textsc{tabresnet}: \url{https://github.com/ArlindKadra/IMN/};  \textsc{tabnet}: \url{https://github.com/dreamquark-ai/tabnet};  \textsc{tabpfn}: \url{https://github.com/PriorLabs/tabpfn}. Numerical embeddings: \url{https://github.com/yandex-research/rtdl-num-embeddings/} (we use \texttt{version="B"} and \texttt{activation=False})}.
For gradient-based models, we train for up to 500 epochs with early stopping patience of 30. 
Rather than tuned as a hyperparameter, the batch size is set to the largest power of 2 not exceeding $|X_{\mathrm{train}}|/10$, capped at 2048.
For \textsc{dndt}, as in \textsc{hndt}, 
we
employ slope annealing for soft binning, reducing softmax temperature from $1$ to $10^{-5}$ on a logarithmic scale across training epochs. 
To mitigate the computational overhead of Jacobian regularization in \textsc{hndt}, we employ an efficient stochastic estimator\footnote{\url{https://github.com/facebookresearch/jacobian_regularizer}} with 1 random projection per sample~\citep{hoffman2019robust}.

\textit{Datasets and hyperparameter search.}
Table~\ref{tab:datasets_transposed} summarizes the datasets after the preprocessing described in Section~\ref{sec:experiments}.
Numerical features are standardized and PLE binning is performed using statistics estimated from the training partition. For categorical features,
a single one-hot vocabulary is constructed from all observed categorical levels, ensuring a consistent feature schema across training, validation, and test partitions while retaining columns corresponding to levels absent from individual partitions.
We follow the model selection protocol described in Section~\ref{sec:experiments}, using the search spaces in Table~\ref{tab:hpo-search-spaces}. Aggregated runtimes for HPO trials for each tested method are given in Table~\ref{tab:runtime}.  To ensure a fair and computationally comparable HPO budget across methods, while keeping the TPE optimization effective within the available search space,  we restrict the number of tuned hyperparameters to at most six. For numerical embeddings,  we set the PLE dimension deterministically to $\min(24, \texttt{n\_emb\_bins})$ and tune only the number of bins, \texttt{n\_emb\_bins}, as the embedding hyperparameter expected to have the greatest influence on predictive performance. 
The multi-class log-loss is computed using the observed fold labels
while retaining the predicted probability distribution over the
full set of classes. AUPR-score is computed with scikit-learn's
\texttt{average\_precision\_score} (AP). 
For binary tasks, we report AP for the positive class
(class~1), using its predicted probability. For multi-class tasks,
we compute one-vs-rest AP for each class and take the unweighted mean
over the full dataset-level class set. Absent classes contribute
zero to the average.
All sources of randomness were initialized using fixed seeds.
We used seed 0 to generate the development/test splits and seed 42 for model
initialization, mini-batch shuffling, and Optuna's TPE sampler in the main
experiments. Stratified cross-validation is performed without shuffling, producing identical folds across methods. We generated the training and validation partitions and the
cross-validation folds once and reused them across all methods.  For the
sensitivity experiments, we repeated the corresponding seed-42 run with
four additional seeds $\{43, 44, 45, 46\}$ (reusing the Optuna-based hyperparameters from the seed-42 run) and aggregated the results over
all five runs. We set the seeds for Python, NumPy, PyTorch, and the
relevant model-specific libraries.

\textit{Nearest neighbors search.}
Nearest neighbors are retrieved over test sets by exact brute-force search.
We compare numerical features using normalized squared Euclidean
distance and categorical features using normalized Hamming distance.
With $m$ total number of features and
$h$ categorical features after one-hot encoding, we express this mixed-type distance as 
\(
\operatorname{dis}(\mathbf{x}_i,\mathbf{x}_j)
=
\frac{m-h}{m}
\mathrm{nse}\!(
\mathbf{x}^{\mathrm{num}}_i,\mathbf{x}^{\mathrm{num}}_j)
+
\frac{h}{m}
\mathrm{hmm}\!(
\mathbf{x}^{\mathrm{cat}}_i,\mathbf{x}^{\mathrm{cat}}_j
),
\)
where
\(
\mathrm{nse}(\mathbf{u},\mathbf{v})
=
\frac{\|\mathbf{u}-\mathbf{v}\|_2^2}
{2\bigl(\|\mathbf{u}\|_2^2+\|\mathbf{v}\|_2^2\bigr)}
\)
and
\(
\mathrm{hmm}(\mathbf{u},\mathbf{v})
=
\frac{1}{h}\sum_{j=1}^{h}
\mathbf{1}\{u_j\neq v_j\}
\). 

\textit{Rule extraction and pruning.}
Following the feature-pruning rationale of~\cite{yang2018deep}, we simplify
the hard routing path rules of \textsc{hndt} and \textsc{dndt} by removing
conditions with zero empirical split entropy. For each explained instance
$\mathbf{x}$, we freeze its thresholds and evaluate them over
$X_{\mathrm{train}}$, containing only the training partition used to fit
the model. These thresholds are instance-specific in \textsc{hndt} and
input-independent in \textsc{dndt}. For each feature $j$, let
\(
q_j(\mathbf{x})
=
\frac{1}{n_{\mathrm{train}}}
\sum_{\mathbf{v}\in X_{\mathrm{train}}}
\mathbf{1}\{v_j>\beta_j(\mathbf{x})\}
\)
denote the fraction of training instances routed right. We compute
the binary entropy as
\(
H_j(\mathbf{x})
=
-q_j(\mathbf{x})\log q_j(\mathbf{x})
-\bigl(1-q_j(\mathbf{x})\bigr)
 \log\bigl(1-q_j(\mathbf{x})\bigr),
\)
with $0\log 0=0$, and retain only conditions with $H_j(\mathbf{x})>0$.
Thus, conditions whose splits route all training instances to the same
branch are removed, 
potentially discarding informative conditions when the query instance follows the opposite branch. Anyway, we show below that this effect is negligible under our experimental conditions.
All reported rule metrics
and qualitative examples for \textsc{hndt}, its ablation variants, and
\textsc{dndt} use these pruned rules. Precision therefore measures their
empirical consistency with model predictions, including any effects of
the additional coverage introduced by pruning. Pruning affects only the explanation, leaving all predictive splits intact.

Table~\ref{tab:pruning-median-combined} complements 
Figure~\ref{fig:rules_stability} by comparing unpruned and 
entropy-pruned rules for \textsc{hndt} and \textsc{dndt}, with 
\textsc{cdt} and \textsc{gradtree} as references. Results are reported 
as medians across datasets of within-dataset query averages for 
$K=3,5,10$.
For both \textsc{hndt} and \textsc{dndt}, pruning does not introduce 
any additional covered neighbors in the evaluated neighborhoods.
Consequently, coverage, precision (where defined), and the fraction 
of queries without covered neighbors remain unchanged.
Under the studied experimental conditions, pruning therefore 
preserves the set of covered neighbors, with no predicted class changes.
The neighborhood baseline measures the fraction of all $K$ neighbors
sharing the query's predicted class and is averaged over the same
queries used to compute precision. The median of the dataset-level
paired differences between precision and baseline is positive for
all methods and neighborhood sizes. For $K=3,5,10$, \textsc{hndt}
achieves precision strictly above the baseline in $11/19$, $14/19$,
and $16/19$ evaluable datasets, respectively, while \textsc{dndt}
does so in $14/18$, $15/18$, and $17/18$ datasets, tying the baseline
in the remaining cases. Both \textsc{cdt} and \textsc{gradtree}
consistently exceed the baseline across all $20$ datasets and
neighborhood sizes.

\input{pruning_comparison_table_median_K3_5_10_with_baseline_paired_difference}

\input{hpo_search_spaces}

\input{optuna_runtime_averages}

\section{Additional Performance and Robustness Analyses}
\label{app:more}

\begin{figure}[t]
    \centering
   \includegraphics[trim={0 4mm 0 0}, clip, height=0.3\columnwidth]{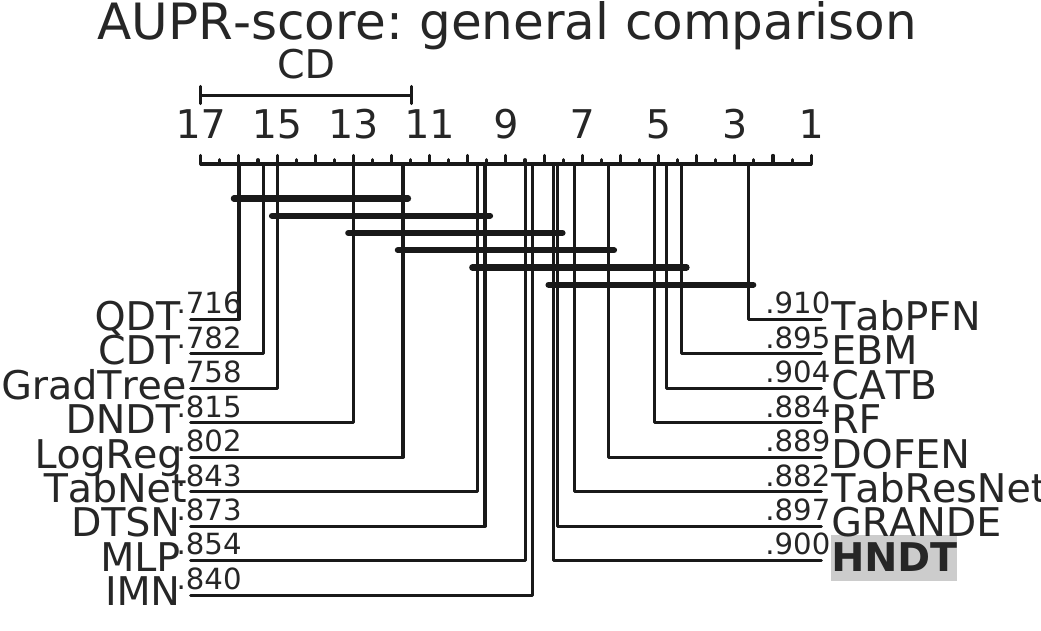}
   \raisebox{0.2\height}{
    \includegraphics[trim={0 6mm 0 0}, clip, height=0.2\columnwidth]{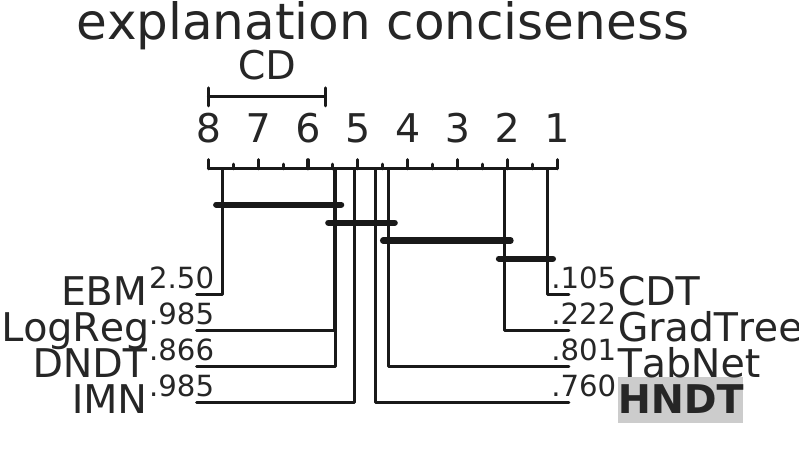}
    }
    \caption{Critical difference diagrams for test-set macro AUPR-score ($\uparrow$) and explanation conciseness ($\downarrow$) across datasets.
    Methods are ranked within each dataset, with rank~1 assigned to the
    best result and average ranks assigned to equal values; these ranks
    are then averaged across datasets (displayed rankings use unrounded values). The median values across datasets are reported for each method as additional aggregated metrics. 
    Friedman omnibus tests yield
$\chi_F^2(16){=}202.71$, $p$-value=2.2e-34 
for AUPR-score, and
$\chi_F^2(7){=}103.43$, $p$-value=2.1e-19
for conciseness.
The Friedman statistics are corrected for ties.
Nemenyi comparisons use a family-wise significance level of
$\alpha=0.05$, with critical differences of $5.52$ and $2.35$,
respectively. Horizontal bars connect methods whose differences are not statistically significant; absolute average-rank differences exceeding the corresponding critical difference are significant. Best models to the right.}
    \label{fig:aucpr_ranks}
\end{figure}

To further analyze the predictive performance and computational trade-offs,
we report supplementary analyses and metrics to quantify accuracy.

\begin{figure}[t]
    \centering
    \includegraphics[trim={0 0 0 0}, clip, height=0.3\textwidth]{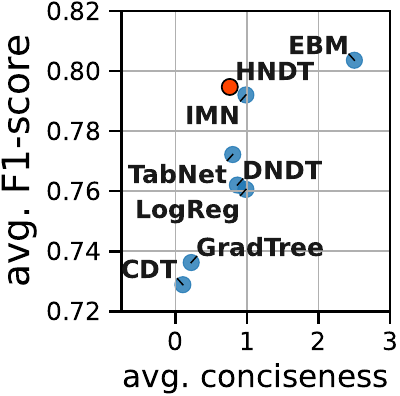}\hfill
  \includegraphics[trim={18mm 0 0 0}, clip, height=0.3\textwidth]{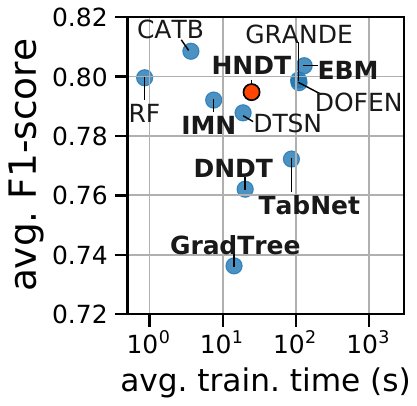}\hfill
  \includegraphics[trim={18mm 0 0 0}, clip, height=0.3\textwidth]{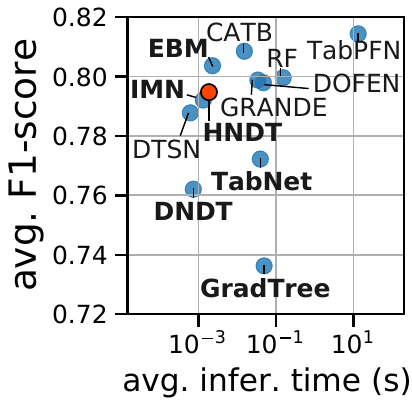} 
    \caption{
    Average predictive performance in terms of macro-F1 score vs. 
    rule conciseness and training/inference time. Best models to the upper-left. In bold, interpretable models with axis-aligned explanations.}
    \label{fig:f1_ranks}
\end{figure}

\textit{Critical difference plots for AUPR-score performance and conciseness.}
Figure~\ref{fig:aucpr_ranks} complements the reference-based Holm-adjusted Wilcoxon
comparisons in Table~\ref{tab:aucpr_ranks} with all-pairs Nemenyi
comparisons following a Friedman omnibus test, using a family-wise
significance level of $\alpha=0.05$. Because the analyses address different comparison families and
use different test statistics, their significance decisions
need not coincide. Analyses are performed with
\texttt{autorank}\footnote{\url{https://github.com/sherbold/autorank}}.
Non-significant comparisons indicate insufficient evidence of a
difference and do not establish equivalence.
\textsc{hndt} ranks eighth by average AUPR rank, ahead of all
conventional white-box models, including \textsc{logreg},
\textsc{cdt}, and \textsc{qdt}. Under the Nemenyi test, no statistically
significant differences are detected between \textsc{hndt} and the black-box
baselines \textsc{tabpfn}, \textsc{catb}, and \textsc{grande},
or the complex self-interpretable models \textsc{imn},
\textsc{dtsn}, and \textsc{tabnet}.
For explanation conciseness, \textsc{hndt} ranks fourth among
interpretable methods, with no statistically significant differences
from \textsc{dndt}, \textsc{imn}, \textsc{tabnet}, or \textsc{logreg}.

\textit{Trade-offs between F1-score, explanation
conciseness, and computational cost.}
Figure~\ref{fig:f1_ranks} repeats the trade-off analysis of Figure~\ref{fig:runtime_scatter} using macro-averaged F1-score. The qualitative conclusions remain similar, supporting their robustness to the predictive metric.

\begin{figure}[t]
    \centering
  \includegraphics[trim={0 0 0 0}, clip, height=0.28\columnwidth]{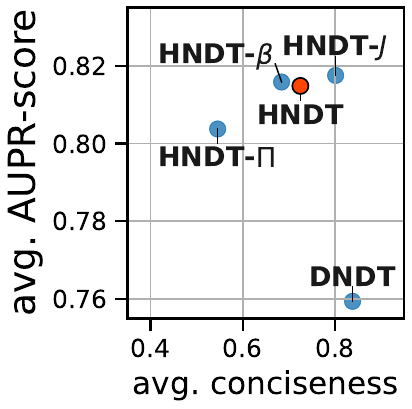}
  \includegraphics[trim={20mm 0 0 0}, clip, height=0.28\columnwidth]{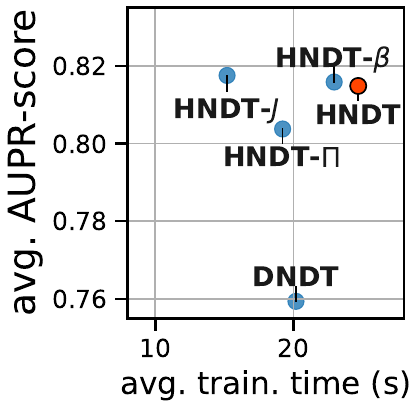}
  \includegraphics[trim={20mm 0 0 0}, clip, height=0.28\columnwidth]{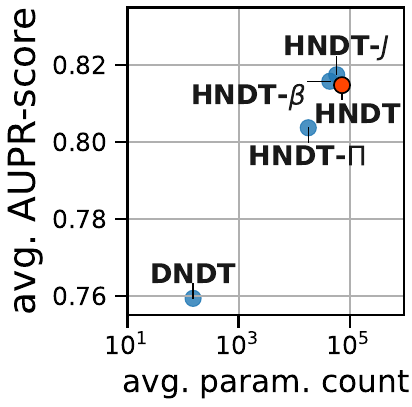}
  \includegraphics[trim={0 0 0 0}, clip, height=0.28\columnwidth]{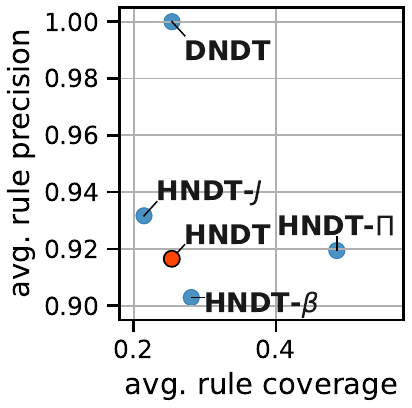}
    
    \caption{Average tradeoffs across datasets for full \textsc{hndt} and its architectural/regularization variants.
    From left to right:
    AUPR versus rule conciseness, training time, and parameter count (best models to the upper-left); 
    rule precision versus coverage with neighborhoods size $K=5$ (best models to the upper-right). The orange point denotes full \textsc{hndt}; $\lambda{=}\infty$ denotes globally learned parameters replacing the corresponding HN.}
\label{fig:architecture_ablation}
\end{figure}

\textit{Additional architectural ablation results.}
Figure~\ref{fig:architecture_ablation} complements the AUPR
comparisons in Table~\ref{tab:aucpr_ranks} with explanation
conciseness, training time, parameter count, and local rule
precision and coverage ($K=5$). 
Removing Jacobian regularization (\textsc{hndt}-$J$) reduces
training time, partly through avoiding Jacobian computations. Globally shared thresholds (\textsc{hndt}-$\beta$) retain competitive AUPR slightly shorter training time. Globally shared scores (\textsc{hndt}-$\mathit{\Pi}$) reduce parameter count but incur a larger AUPR reduction, while the global \textsc{hndt} (\textsc{dndt}) uses orders of magnitude fewer parameters at the greatest predictive cost. 
\textsc{hndt} achieves higher rule precision than the global-threshold variant \textsc{hndt}-$\beta$ at similar coverage, but slightly lower precision and higher coverage than  \textsc{hndt}-$J$. Global class-score variant \textsc{hndt}-$\mathit{\Pi}$ yields the broadest coverage with precision comparable to \textsc{hndt}, whereas global \textsc{dndt} attains perfect precision.

\begin{figure}[t]
    \centering
    \includegraphics[trim={0 0 24mm 0}, clip,height=0.22\columnwidth]{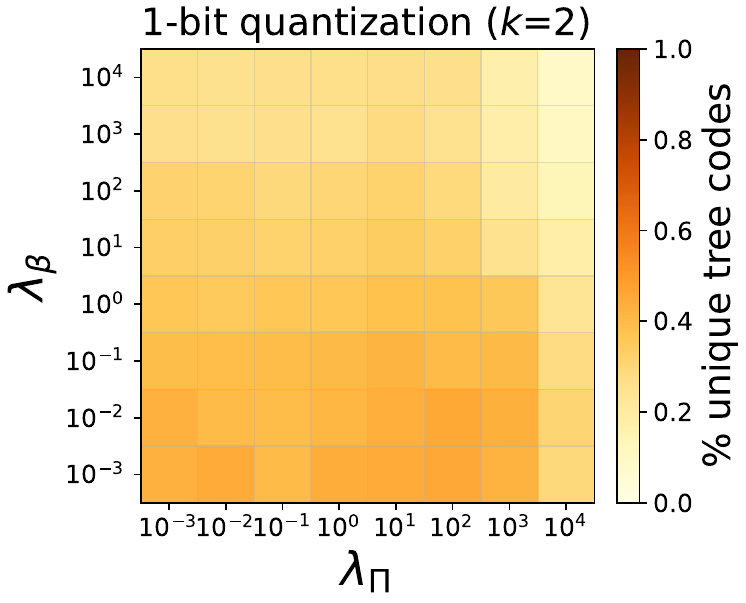}%
    \hfill
    \includegraphics[trim={22mm 0 24mm 0}, clip,height=0.22\columnwidth]{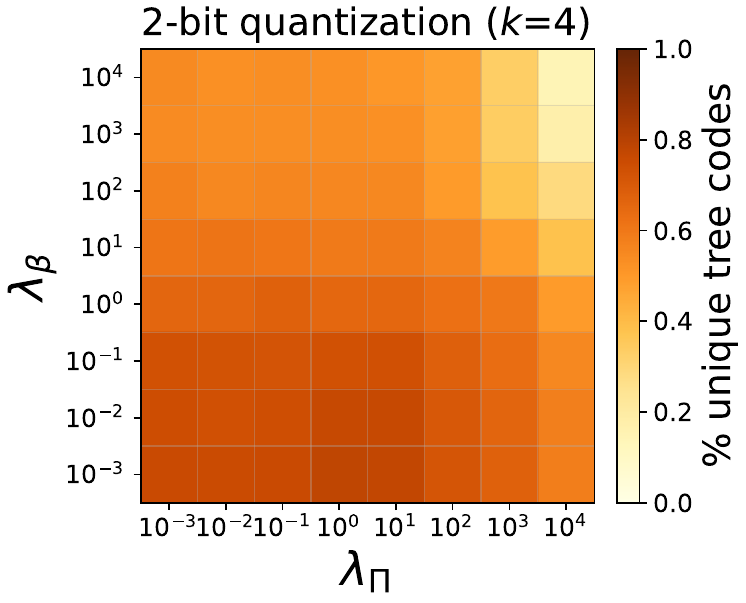}%
    \hfill
    \includegraphics[trim={22mm 0 24mm 0}, clip,height=0.22\columnwidth]{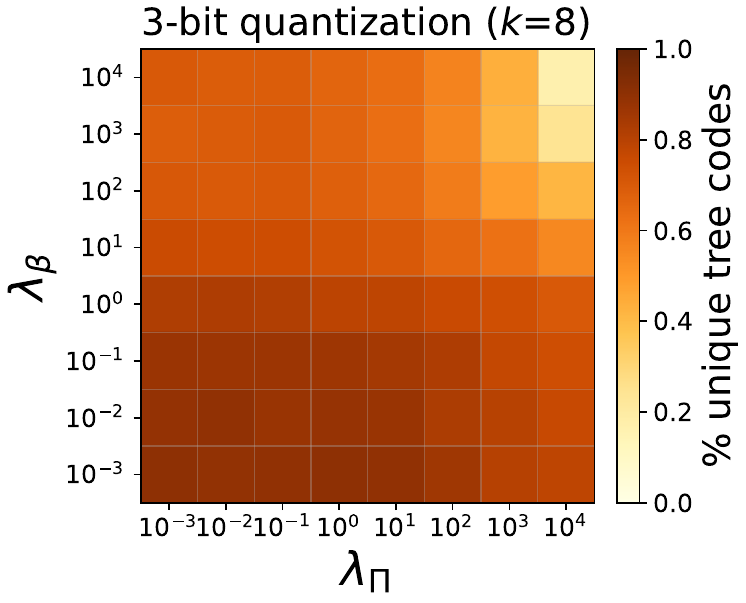}%
    \hfill
    \includegraphics[trim={22mm 0 24mm 0}, clip,height=0.22\columnwidth]{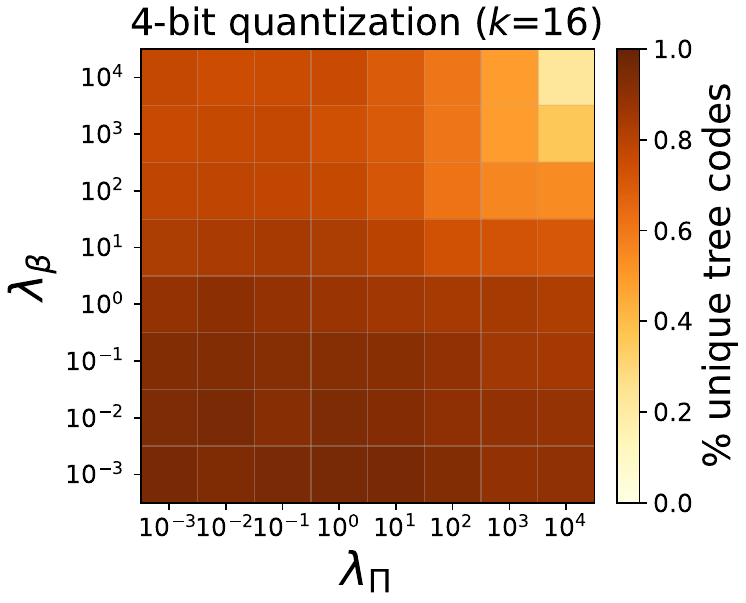}%
    \hfill
    \includegraphics[trim={22mm 0 0 0}, clip,height=0.22\columnwidth]{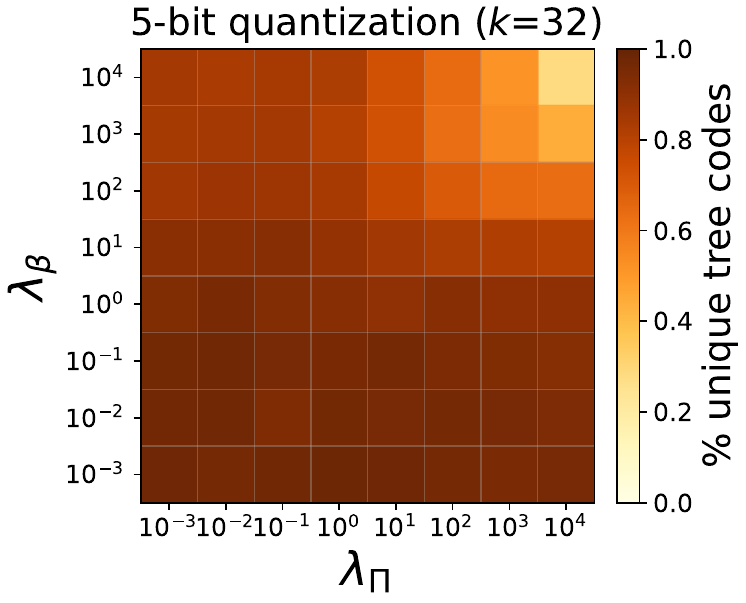}
    \caption{Fraction of distinct parameter codes across regularization strengths $\lambda_\beta$ and $\lambda_{\mathit{\Pi}}$, using 1--5 bits per parameter block ($k=2,4,8,16,32$) centroids per subspace, respectively). Diversity decreases with increasing $\lambda_\beta$, and the reduction associated with $\lambda_{\mathit{\Pi}}$ is most pronounced at large $\lambda_\beta$. The color scale is shared across panels.
    }
    \label{fig:tree_sensitivity_optuna_bits}
\end{figure}

\textit{Robustness to tree quantization resolution.}
Figure~\ref{fig:tree_sensitivity_optuna_bits} repeats the tree diversity analysis with \(k\in\{2,4,8,16,32\}\) centroids per subspace. Finer quantization increases the absolute fraction of distinct tree parameter codes, while preserving the main qualitative regularization patterns. Jointly strong penalties consistently yield the lowest diversity.

\section{Sensitivity Analyses with Fixed Hyperparameters}
\label{app:sensitivity}

To further analyze the effect of Jacobian regularization and numerical embeddings, we report supplementary results of \textsc{hndt} trained with a fixed architecture, 
without tuning hyperparameters for better accuracy as shown in the main paper. Specifically, we use a MLP backbone with \texttt{n\_layers}=$2$, numerical embeddings with \texttt{n\_emb\_bins}=$16$ and \texttt{n\_emb\_dim}=$16$, \texttt{learning\_rate}=$0.001$ and \texttt{dropout\_rate}=$0.2$ ($p{=}1$ as default). Within each dataset, we vary only the regularization strengths $\lambda_\beta$ and $\lambda_{\mathit{\Pi}}$, keeping all other hyperparameters and data partitions fixed. The remaining procedures follow those of Sections~\ref{sec:sensitivity}--\ref{sec:scalability}.

\begin{figure}[t]
    \centering
\includegraphics[height=0.245\columnwidth]{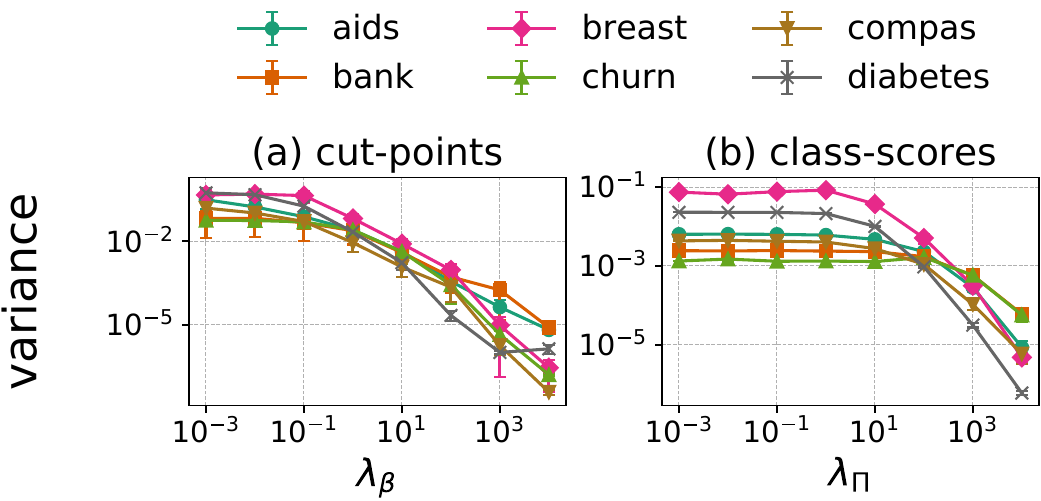}
    \hfill
    \includegraphics[trim={18mm 0 0 0}, clip, height=0.245\columnwidth]{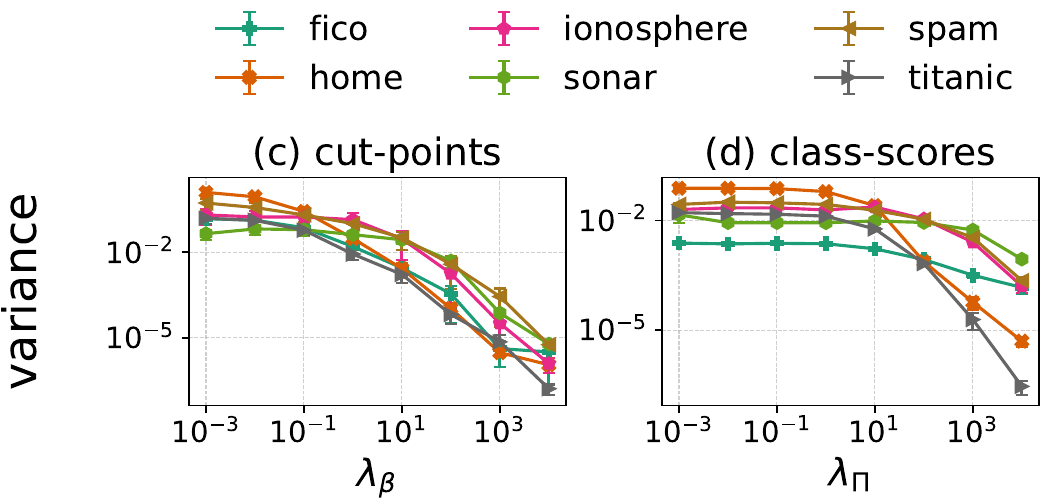}
    \caption{Average variance across test instances of the generated cut-points $\boldsymbol{\beta}(\mathbf{x})$ and class-scores $\boldsymbol{\mathit{\Pi}}(\mathbf{x})$ on representative datasets, as the corresponding regularizer increases. Panels (a–b) and (c–d) show two groups of six datasets.}
    \label{fig:lambda_sensitivity}
\end{figure}

\textit{Variance of generated tree parameters.}
Figure~\ref{fig:lambda_sensitivity} analyzes the effect of the regularization strengths $\lambda_\beta$ and $\lambda_{\Pi}$ on the variance of the generated tree parameters. 
For a test set with $n_{\mathrm{test}}$ instances, we quantify the across-instance variability of the generated cut-points and leaf scores as
\[
S^2({\boldsymbol{\beta}_{\mathrm{test}}})
=
\frac{1}{m}
\sum_{j=1}^{m}
\operatorname{Var}_{i=1,\ldots,n_{\mathrm{test}}}
\!\left[\beta_j(\mathbf{x}_i)\right], \qquad 
S^2({\boldsymbol{\mathit{\Pi}}_{\mathrm{test}}})
=
\frac{1}{2mc}
\sum_{k=1}^{2mc}
\operatorname{Var}_{i=1,\ldots,n_{\mathrm{test}}}
\!\left[\mathit{\Pi}_{k}(\mathbf{x}_i)\right],
\]
where $m$ is the number of input features and $c$ the number of classes.
The left panel shows that both quantities generally decrease as their corresponding regularization strength increases, confirming that the Jacobian penalties constrain the variability of the generated parameters with the input, and progressively shift \textsc{hndt} toward 
lower variance of the generated parameters across test queries.

\begin{figure}[t]
    \centering
    \includegraphics[height=0.29\columnwidth]{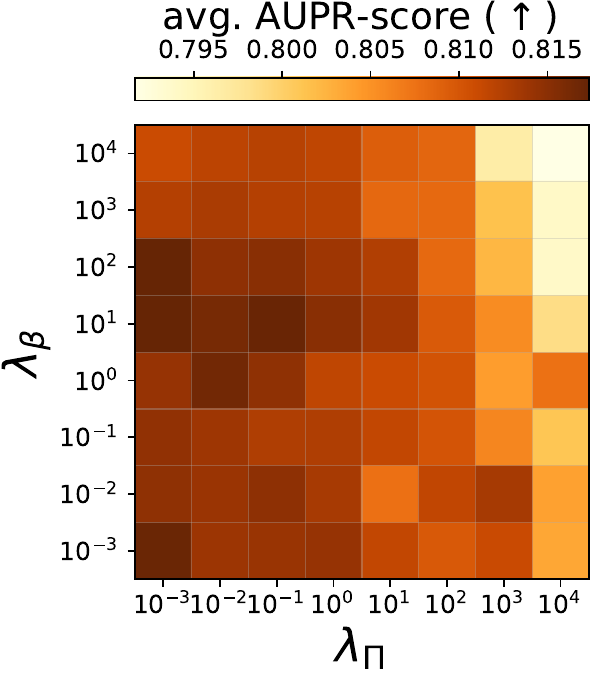}%
    \hfill
    \includegraphics[trim={9mm 0 0 0}, clip,height=0.29\columnwidth]{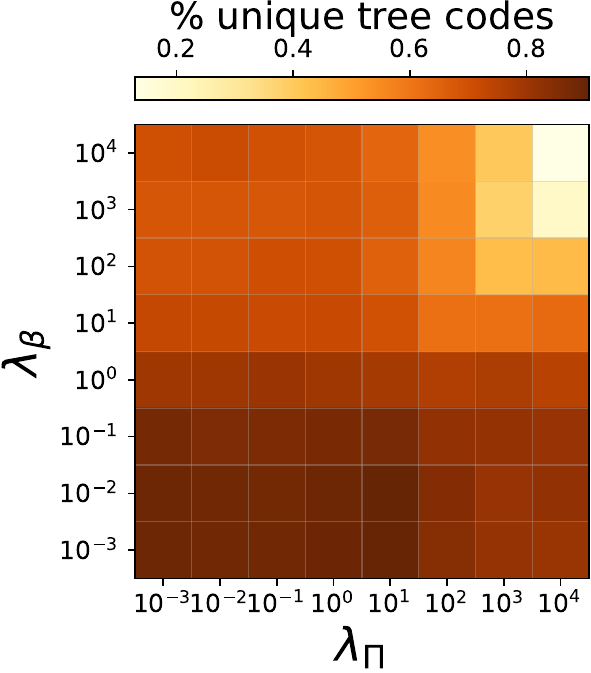}%
    \hfill
    \includegraphics[trim={9mm 0 0 0}, clip,height=0.29\columnwidth]{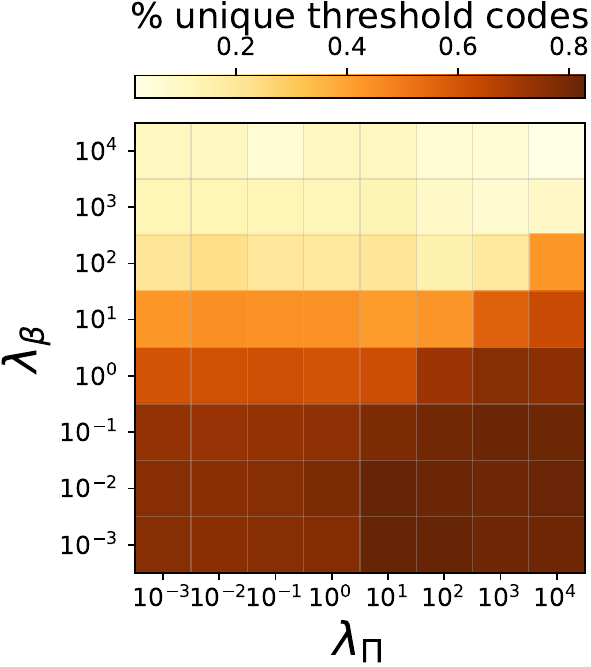}
    \hfill
    \includegraphics[trim={9mm 0 0 0}, clip,height=0.29\columnwidth]{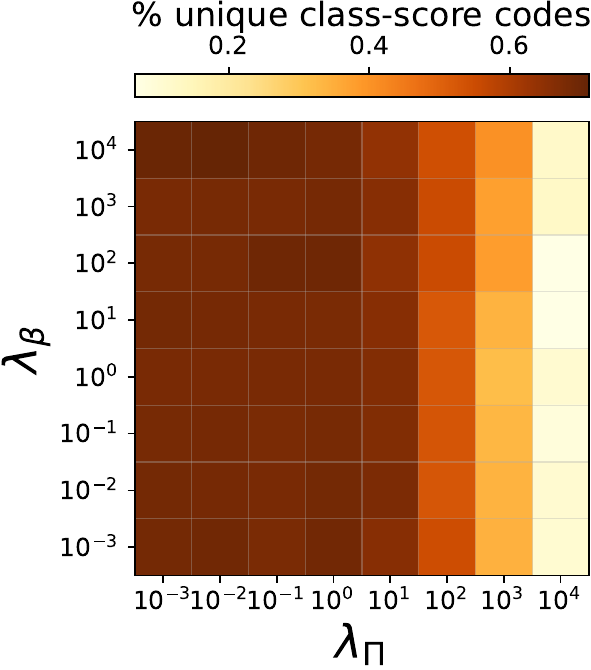}%
    \\
    \includegraphics[height=0.29\columnwidth]{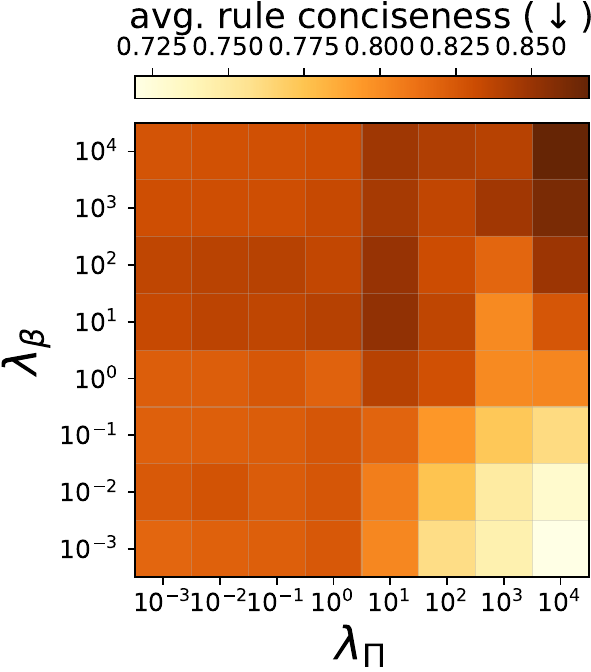}
    \hfill
    \includegraphics[trim={9mm 0 0 0}, clip,height=0.29\columnwidth]{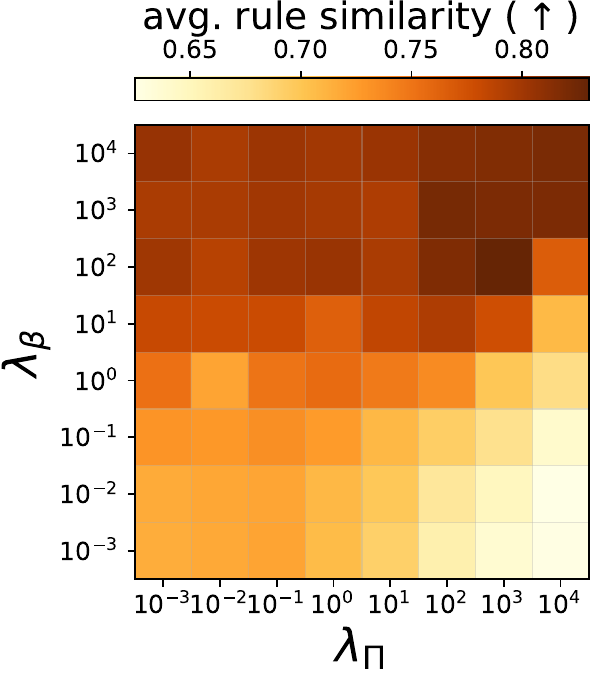}
    \hfill
    \includegraphics[trim={9mm 0 0 0}, clip,height=0.29\columnwidth]{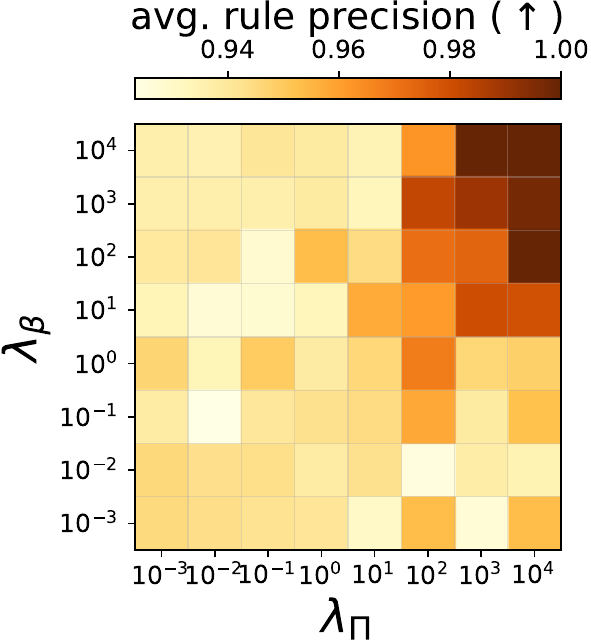}%
    \hfill
    \includegraphics[trim={9mm 0 0 0}, clip,height=0.29\columnwidth]{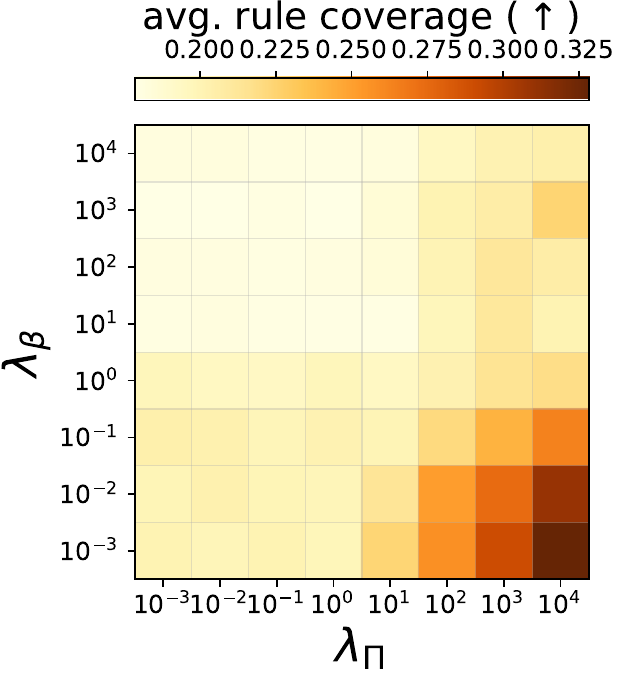}
    \caption{
    Average predictive performance, variability of tree codes and rule average metrics over datasets and across regularization strengths $\lambda_\beta$ and $\lambda_{\mathit{\Pi}}$. Top, from left to right: AUPR test scores, fraction of distinct quantized trees, threshold code, and class-score codes. 
    Bottom, from left to right: rule conciseness, similarity, precision, and coverage.
    Arrows indicate the preferred direction where applicable; darker colors indicate larger values.
    }
    \label{fig:tree_sensitivity}
\end{figure}

\textit{Sensitivity to smoothness regularization.}
Figure~\ref{fig:tree_sensitivity} broadly reproduces the regularization trends observed in Figures~\ref{fig:tree_sensitivity_optuna}--\ref{fig:rule_sensitivity_optuna}. Increasing $\lambda_\beta$ primarily reduces threshold-code diversity, whereas increasing $\lambda_\mathit{\Pi}$ primarily reduces class-score-code diversity, with joint strong regularization yielding the lowest overall tree diversity. A notable difference is that, under the fixed configuration, increasing $\lambda_\mathit{\Pi}$ produces a clearer reduction in predictive performance, particularly when $\lambda_\beta$ is also large. At the rule level, stronger threshold regularization generally increases similarity and reduces coverage. The effect of score regularization depends on $\lambda_\beta$: with weak threshold regularization, it reduces similarity and increases coverage, whereas with strong threshold regularization, similarity remains high and precision generally improves. Rule precision remains high throughout the explored settings. These results support the qualitative regularization patterns identified in the main analysis with model selection, while showing that their predictive cost depends on the underlying hyperparameters configuration.

\begin{figure}[t]
    \centering
  \includegraphics[trim={0 0 0 0}, clip, height=0.28\columnwidth]{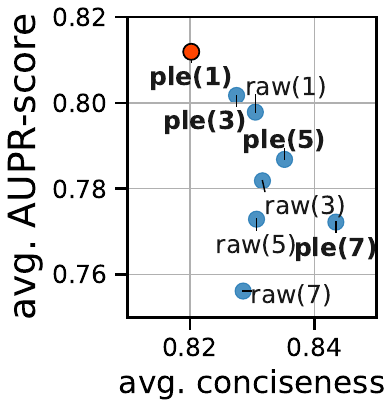}
  \includegraphics[trim={18mm 0 0 0}, clip, height=0.28\columnwidth]{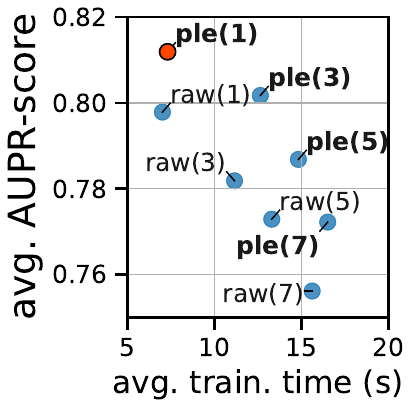}
  \includegraphics[trim={20mm 0 0 0}, clip, height=0.28\columnwidth]{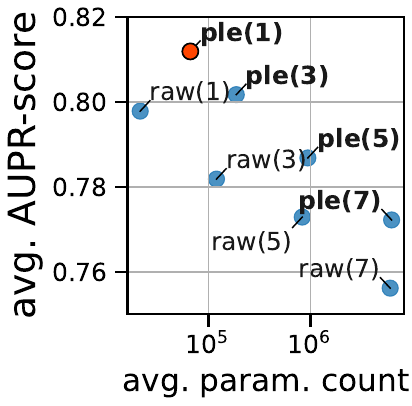}
  \includegraphics[trim={0 0 0 0}, clip, height=0.28\columnwidth]{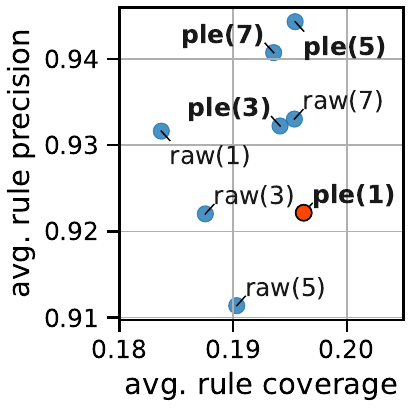}
    
    \caption{Effects of numerical embeddings and sub-path length. From left to right:
AUPR versus rule conciseness, training time, and parameter count (best models to the upper-left); 
rule precision versus coverage with neighborhoods size $K=5$ (best models to the upper-right).
\texttt{ple} and \texttt{raw} denote numerical inputs with and without numerical embeddings, respectively; the number within parenthesis indicates
$p$. The orange point highlights the main configuration with \texttt{ple} and $p=1$.}
\label{fig:subpath_ablation}
\end{figure}

\textit{Sensitivity to PLE and intermediate sub-path lengths.}
Figure~\ref{fig:subpath_ablation} reproduces the main trends of Section~\ref{sec:scalability} under the fixed configuration: PLE improves average AUPR at every evaluated sub-path length, while increasing \(p\) reduces predictive performance and increases parameter count. Longer sub-paths improve rule precision with PLE, with comparatively small changes in coverage. These results support the qualitative conclusions obtained in the main analysis with model selection in Figure~\ref{fig:subpath_ablation_optuna}.

\section{Theoretical Results and Proofs}
\label{app:theorems}

\begin{theorem}[Axis-aligned rules as multi-way DNDT paths]
\label{thm:rule-dndt-equivalence}
Let $\mathcal{X}=\mathcal{X}_1\times\cdots\times\mathcal{X}_m$,
where each feature domain $\mathcal{X}_j\subset\mathbb{R}$ is
nonempty and bounded. Let
\[
\mathcal{R}_{\mathbf{x}}
=
\left\{
\mathbf{u}\in\mathcal{X}:
v_{j,\mathbf{x}}^{(-)}<u_j\leq v_{j,\mathbf{x}}^{(+)},
~ j=1,\ldots,m
\right\}
\]
be the axis-aligned local decision rule for instance $\mathbf{x}$,
where
\(
-\infty\leq v_{j,\mathbf{x}}^{(-)}
<v_{j,\mathbf{x}}^{(+)}\leq+\infty.
\)
The bounds $-\infty$ and $+\infty$ denote the absence of a lower
and upper constraint, respectively.

Assume that cut-points in \textsc{dndt} may be arbitrary finite real numbers,
including values outside the feature domains, and that empty
branches are allowed. Define hard routing by selecting the
smallest-index maximizing binning logit, so that equality at a
cut-point is assigned to the bin on its left.
Then, for every integer $d\geq3$, $\mathcal{R}_{\mathbf{x}}$ is
exactly the region associated with a root-to-leaf path in a
hard routing $d$-ary \textsc{dndt} of depth $m$, with one split per feature
along each path. Conversely, every such path defines an
axis-aligned rule of this form. Ternary branching is minimal
in general under the one-split-per-feature restriction.
\end{theorem}

\begin{proof}
Consider a $d$-ary split on feature $j$, parameterized by
$d-1$ finite, ordered cut-points
\[
\beta_{j,1}<\beta_{j,2}<\cdots<\beta_{j,d-1}.
\]
Under the stated hard routing convention, these cut-points
define the intervals
\[
\begin{aligned}
B_{j,1} &= (-\infty,\beta_{j,1}],\\
B_{j,r} &= (\beta_{j,r-1},\beta_{j,r}],
    && r=2,\ldots,d-1,\\
B_{j,d} &= (\beta_{j,d-1},+\infty).
\end{aligned}
\]
Their intersections with $\mathcal{X}_j$ partition the feature
domain. We select a branch representing the constraint on
feature $j$ as follows.

\begin{itemize}
    \item
    If both bounds are finite, choose
    $r_j\in\{2,\ldots,d-1\}$ and set
    \(
    \beta_{j,r_j-1}=v_{j,\mathbf{x}}^{(-)}\) and 
    \(
    \beta_{j,r_j}=v_{j,\mathbf{x}}^{(+)}.
    \)
    The selected branch is
    \(
    B_{j,r_j}
    =
    \bigl(v_{j,\mathbf{x}}^{(-)},
          v_{j,\mathbf{x}}^{(+)}\bigr].
    \)
    Place any preceding cut-points strictly below
    $v_{j,\mathbf{x}}^{(-)}$ and any following cut-points
    strictly above $v_{j,\mathbf{x}}^{(+)}$, preserving their
    ordering. These additional cut-points do not subdivide
    the selected branch.

    \item
    If only the upper bound is finite, set
    \(
    \beta_{j,1}=v_{j,\mathbf{x}}^{(+)}
    \)
    and select
    \(
    B_{j,1}=(-\infty,v_{j,\mathbf{x}}^{(+)}].
    \)
    Place all remaining cut-points strictly above
    $v_{j,\mathbf{x}}^{(+)}$, in increasing order.

    \item
    If only the lower bound is finite, set
    \(
    \beta_{j,d-1}=v_{j,\mathbf{x}}^{(-)}
    \)
    and select
    \(
    B_{j,d}=(v_{j,\mathbf{x}}^{(-)},+\infty).
    \)
    Place all preceding cut-points strictly below
    $v_{j,\mathbf{x}}^{(-)}$, in increasing order.

    \item
    If feature $j$ is unconstrained, place all cut-points
    strictly above $\sup\mathcal{X}_j$ and select the first
    branch. Since $\mathcal{X}_j$ is bounded, this is possible
    with finite cut-points, and every admissible value of
    $u_j$ follows the selected branch.
\end{itemize}

Applying this construction independently at levels
$j=1,\ldots,m$, an input $\mathbf{u}\in\mathcal{X}$ follows
the selected path if and only if
\(
v_{j,\mathbf{x}}^{(-)}<u_j\leq v_{j,\mathbf{x}}^{(+)}.
\)
Hence the corresponding path region is 
\[
\left\{
\mathbf{u}\in\mathcal{X}:
v_{j,\mathbf{x}}^{(-)}<u_j\leq v_{j,\mathbf{x}}^{(+)}, ~j=1,\ldots,m
\right\}
=
\mathcal{R}_{\mathbf{x}}.
\]
Conversely, each path selects one interval per feature and
therefore defines an axis-aligned rule of the stated form.

The ternary case \(d=3\) is the minimal construction: its two cut-points suffice to delimit any two-sided
interval, whereas a single binary threshold split cannot
represent, for example, $(1/3,2/3]$ on $[0,1]$.
Thus ternary branching is minimal in general when each
feature is split only once. For every
\(d>3\), the same representation remains valid because the additional
cut-points can be placed outside the selected interval and therefore do
not modify the corresponding path condition.
\end{proof}

The result establishes representational equivalence for multi-way \textsc{dndt}s.
Our experiments evaluate the more compact binary formulation and therefore assess its practical effectiveness rather than the theorem’s exact equivalence.

\begin{theorem}[Equivalence of local precision and agreement]
\label{thm:precision-agreement-equivalence}
Let $F(\mathbf{x})=f(\mathbf{x};\mathcal{T}(\mathbf{x}))$
denote the full \textsc{hndt} predictor, and 
let
$\mathcal{R}_{\mathbf{x}}$ be the  unpruned active decision rule
associated with the instance-specific tree
$\mathcal{T}(\mathbf{x})$ for instance $\mathbf{x}$.
Moreover, let 
\(\hat k(\mathbf{u})=\arg\max_k F_k(\mathbf{u})\) and \(
\hat k_{\mathbf{x}}(\mathbf{u})=\arg\max_k f_k(\mathbf{u};\mathcal{T}(\mathbf{x}))
\) respectively the predicted class by the full predictor  $F(\cdot)$ and by the fixed tree $f(\cdot;\mathcal{T}(\mathbf{x}))$.
Under hard routing, local rule precision is equivalent
to the agreement between $F(\cdot)$ and
$f(\cdot;\mathcal{T}(\mathbf{x}))$, restricted to
neighbors satisfying $\mathcal{R}_{\mathbf{x}}$.
Formally, provided that at least one neighbor satisfies
the rule,
\begin{equation}
\operatorname{prc}_K(\mathcal{R}_{\mathbf{x}})
=
\frac{
\sum_{\mathbf{u}\in\mathcal{N}_K(\mathbf{x})}
\mathbf{1}\{\mathbf{u}\in\mathcal{R}_{\mathbf{x}}\}
\mathbf{1}\{\hat{k}(\mathbf{u})=\hat{k}_{\mathbf{x}}(\mathbf{u})\}
}{
\sum_{\mathbf{u}\in\mathcal{N}_K(\mathbf{x})}
\mathbf{1}\{\mathbf{u}\in\mathcal{R}_{\mathbf{x}}\}
}.
\label{eq:precision_agreement}
\end{equation}
\end{theorem}

\begin{proof}
Under hard routing, any instance
$\mathbf{u}$ satisfying $\mathcal{R}_{\mathbf{x}}$
reaches the same leaf of the fixed tree
$\mathcal{T}(\mathbf{x})$ as $\mathbf{x}$.
Consequently,
\begin{equation}
\mathbf{u}\in\mathcal{R}_{\mathbf{x}}
\implies
f(\mathbf{u};\mathcal{T}(\mathbf{x}))
=
f(\mathbf{x};\mathcal{T}(\mathbf{x}))
=
F(\mathbf{x}).
\label{eq:fixed_tree_rule}
\end{equation}

From Eq.~\eqref{eq:fixed_tree_rule}, for every
$\mathbf{u}\in\mathcal{R}_{\mathbf{x}}$ we have \(
\arg\max_k f_k(\mathbf u;\mathcal T(\mathbf x))
=
\arg\max_k F_k(\mathbf x)
\), thus
\begin{equation}
\mathbf{1}\{\hat{k}(\mathbf{u})=\hat{k}(\mathbf{x})\}
=
\mathbf{1}\{\hat{k}(\mathbf{u})=
\hat{k}_{\mathbf{x}}(\mathbf{u})\}.
\end{equation}

Substituting this identity into the definition of
local rule precision yields
Eq.~\eqref{eq:precision_agreement},
establishing the equivalence.
\end{proof}

The theorem concerns unpruned active-path rules. 
In our empirical evaluation, we use entropy-pruned rules for \textsc{hndt} and \textsc{dndt}, as described in Appendix~\ref{app:data}.
The same equivalence is guaranteed whenever the frozen tree assigns the rule’s consequent to every covered neighbor, that is, \(\hat k_{\mathbf x}(\mathbf u)=\hat k(\mathbf x)\) for all \(\mathbf u\in \mathcal{N}_K(\mathbf x)\cap\mathcal R_{\mathbf x}\). 
Otherwise, precision remains an empirical measure of the consistency of the presented rule with the model’s predictions. 
Across all evaluated settings, \textsc{dndt} retained precision one despite the use of pruned rules. Thus, no loss of precision due to pruning was observed for this baseline under our experimental conditions.

\end{document}

%% file: pruning_comparison_table_median_K3_5_10_with_baseline_paired_difference.tex
\begin{table}[t]
\centering
\caption{Comparison of unpruned and unconditional entropy-pruned rules. Metric triples report dataset medians for $K=3/5/10$. The baseline is the fraction of all $K$ neighbors sharing the query's predicted class. The additional row for each method reports the number of datasets with precision strictly above the baseline, out of datasets with defined precision, in the same $K$ order. 
Medians are taken across 20 datasets, excluding undefined dataset precision, baseline, and paired-difference values (19 datasets for \textsc{hndt}, 18 for \textsc{dndt}, 20 for \textsc{cdt} and \textsc{gradtree}).
The paired difference is computed as precision minus baseline within each dataset before taking the median across datasets. Within-dataset means use all queries for coverage and the uncovered-query fraction, and queries with at least one covered neighbor for both precision (including zeros) and the neighborhood baseline.   Each rule set evaluates $18,699$ queries. Raw numbers are reported for the newly covered neighbors admitted by pruning; -- denotes not applicable.}
\label{tab:pruning-median-combined}
\scriptsize
\setlength{\tabcolsep}{2pt}
\renewcommand{\arraystretch}{1.1}
\resizebox{\linewidth}{!}{%
\begin{tabular}{@{}lccccr@{}}
\toprule
Method & Coverage & Precision & \shortstack{Paired difference\\(precision $-$ baseline)} & \shortstack{Queries without\\covered neighbors} & \shortstack{Newly covered\\ neighbors} \\
\midrule
\textsc{hndt} (unpruned) & $.1282/.1023/.0834$ & $.9348/.9259/.9286$ & $.0032/.0088/.0223$ & $.7651/.7538/.7380$ & -- \\
\textsc{hndt} (pruned) & $.1282/.1023/.0834$ & $.9348/.9259/.9286$ & $.0032/.0088/.0223$ & $.7651/.7538/.7380$ & $0/0/0$ \\
\multicolumn{6}{@{}l@{}}{\textit{Datasets with precision $>$ baseline:} $11/19,\ 14/19,\ 16/19$ (both rule sets).} \\
\addlinespace
\textsc{dndt} (unpruned) & $.1143/.0991/.0817$ & $1.0/1.0/1.0$ & $.0431/.0618/.0925$ & $.7717/.7484/.7087$ & -- \\
\textsc{dndt} (pruned) & $.1143/.0991/.0817$ & $1.0/1.0/1.0$ & $.0431/.0618/.0925$ & $.7717/.7484/.7087$ & $0/0/0$ \\
\multicolumn{6}{@{}l@{}}{\textit{Datasets with precision $>$ baseline:} $14/18,\ 15/18,\ 17/18$ (both rule sets).} \\
\addlinespace
\textsc{cdt} & $.6553/.6415/.6320$ & $1.0/1.0/1.0$ & $.0934/.1177/.1501$ & $.1175/.0659/.0281$ & -- \\
\multicolumn{6}{@{}l@{}}{\textit{Datasets with precision $>$ baseline:} $20/20,\ 20/20,\ 20/20$.} \\
\textsc{gradtree} & $.5611/.5395/.5130$ & $1.0/1.0/1.0$ & $.0685/.0967/.1364$ & $.2277/.1615/.0872$ & -- \\
\multicolumn{6}{@{}l@{}}{\textit{Datasets with precision $>$ baseline:} $20/20,\ 20/20,\ 20/20$.} \\
\bottomrule
\end{tabular}
}

\end{table}

%% file: hpo_search_spaces.tex
\begin{table}[t]
\centering
\caption{Hyperparameter search spaces used for Optuna HPO.
Intervals denote continuous ranges unless marked with
$^{\mathrm{i}}$, which indicates integer ranges;
explicit sets denote categorical choices.
$^\dagger$ indicates logarithmic sampling.
References to another model indicate identical search distributions
for the shared hyperparameters; each model is tuned independently.
$^*$For \textsc{grande}, the same tuned value is used for
\texttt{learning\_rate\_index}, \texttt{learning\_rate\_values},
and \texttt{learning\_rate\_leaf}.}
\label{tab:hpo-search-spaces}
\tiny
\setlength{\tabcolsep}{3pt}
\resizebox{\linewidth}{!}{%
\renewcommand{\arraystretch}{1.07}
\begin{tabular}[t]{@{}lll@{}}
\toprule
\textbf{Model} & \textbf{Hyperparameter} & \textbf{Range} \\
\midrule

\textsc{mlp}
& \texttt{learning\_rate} & $[10^{-4}, 3\times10^{-1}]^\dagger$ \\
& \texttt{n\_layers} & $[1,4]^{\mathrm{i}}$ \\
& \texttt{dropout\_rate} & $[0.0,0.3]$ \\
& \texttt{n\_emb\_bins} & $\{4,8,12,16,24,32,48,64\}$ \\
\midrule

\textsc{tabresnet}
& \texttt{learning\_rate} & $[10^{-4}, 3\times10^{-1}]^\dagger$ \\
& \texttt{weight\_decay} & $[10^{-5},10^{-1}]^\dagger$ \\
& \texttt{n\_res\_blocks} & $[1,4]^{\mathrm{i}}$ \\
& \texttt{dropout\_rate} & $[0.0,0.3]$ \\
& \texttt{n\_emb\_bins} & $\{4,8,12,16,24,32,48,64\}$ \\
\midrule

\textsc{hndt}
& \multicolumn{2}{l}{\textsc{mlp} search space, plus:} \\
& \texttt{lambda\_beta} & $[10^{-5},10^{1}]^\dagger$ \\
& \texttt{lambda\_pi} & $[10^{-5},10^{1}]^\dagger$ \\
\midrule

\textsc{logreg}
& \texttt{penalty} & $\{l_1,l_2\}$ \\
& \texttt{C} & $[10^{-5},10^{1}]$ \\
& \texttt{max\_iter} & $[100,1000]^{\mathrm{i}}$ \\
\midrule

\textsc{cdt}
& \texttt{max\_depth} & $[2,12]^{\mathrm{i}}$ \\
& \texttt{min\_spls\_split} & $[0.002,0.2]$ \\
& \texttt{min\_spls\_leaf} & $[0.001,0.2]$ \\
\midrule

\textsc{qdt}
& \multicolumn{2}{l}{\textsc{cdt} search space, plus:} \\
& \texttt{feat\_combinations} & $[2,m]^{\mathrm{i}}$ \\
\midrule

\textsc{dndt}
& \texttt{learning\_rate} & $[10^{-4}, 3\times10^{-1}]^\dagger$ \\
\midrule

\textsc{gradtree}
& \texttt{max\_depth} & $[2,12]^{\mathrm{i}}$ \\
& \texttt{focal\_loss} & $\{\mathrm{True},\mathrm{False}\}$ \\
& \texttt{lr\_index} & $[10^{-4}, 3\times10^{-1}]^\dagger$ \\
& \texttt{lr\_values} & $[10^{-4}, 3\times10^{-1}]^\dagger$ \\
& \texttt{lr\_leaf} & $[10^{-4}, 3\times10^{-1}]^\dagger$ \\
\midrule

\textsc{dtsn}
& \texttt{max\_depth} & $[2,12]^{\mathrm{i}}$ \\
& \texttt{learning\_rate} & $[10^{-4}, 3\times10^{-1}]^\dagger$ \\
& \texttt{lambda\_l1} & $[10^{-6},10^{0}]^\dagger$ \\
\midrule

\textsc{rf}
& \multicolumn{2}{l}{\textsc{cdt} search space, plus:} \\
& \texttt{n\_estimators} & $[50,500]^{\mathrm{i}}$ \\
\bottomrule
\end{tabular}
\hspace{1.5em}
\renewcommand{\arraystretch}{0.85}
\begin{tabular}[t]{@{}lll@{}}
\toprule
\textbf{Model} & \textbf{Hyperparameter} & \textbf{Range} \\
\midrule

\textsc{catb}
& \texttt{n\_estimators} & $[50,500]^{\mathrm{i}}$ \\
& \texttt{max\_depth} & $[2,12]^{\mathrm{i}}$ \\
& \texttt{learning\_rate} & $[10^{-4}, 3\times10^{-1}]^\dagger$ \\
& \texttt{l2\_leaf\_reg} & $[10^{0},10^{1}]^\dagger$ \\
& \texttt{rnd\_strength} & $[1,20]^{\mathrm{i}}$ \\
& \texttt{bagging\_temp} & $[10^{-5},10^{1}]^\dagger$ \\
\midrule

\textsc{grande}
& \texttt{learning\_rates}$^{*}$ & $[10^{-4}, 3\times10^{-1}]^\dagger$ \\
& \texttt{n\_estimators} & $[50,500]^{\mathrm{i}}$ \\
& \texttt{max\_depth} & $[2,6]^{\mathrm{i}}$ \\
& \texttt{focal\_loss} & $\{\mathrm{True},\mathrm{False}\}$ \\
& \texttt{lr\_weights} & $[10^{-4}, 3\times10^{-1}]^\dagger$ \\
& \texttt{dropout\_rate} & $[0.0,0.3]$ \\
\midrule

\textsc{dofen}
& \texttt{n\_forest} & $[50,500]^{\mathrm{i}}$ \\
& \texttt{n\_head} & $\{1,2,4,8\}$ \\
& \texttt{depth} & $[2,6]^{\mathrm{i}}$ \\
& \texttt{m} & $[8,32]^{\mathrm{i}}$ \\
& \texttt{learning\_rate} & $[10^{-4}, 3\times10^{-1}]^\dagger$ \\
& \texttt{dropout\_rate} & $[0.0,0.3]$ \\
\midrule

\textsc{ebm}
& \texttt{smooth\_rnds} & $[0,100]^{\mathrm{i}}$ \\
& \texttt{learning\_rate} & $[10^{-4}, 3\times10^{-1}]^\dagger$ \\
& \texttt{interactions} & $\{\texttt{0x},\texttt{1x},\texttt{2x},\texttt{3x}\}$ \\
& \texttt{min\_spls\_leaf} & $[1,12]^{\mathrm{i}}$ \\
& \texttt{int\_smooth\_rnds} & $[0,100]^{\mathrm{i}}$ \\
& \texttt{min\_hessian} & $[10^{-6},10^{-1}]^\dagger$ \\
\midrule

\textsc{imn}
& \multicolumn{2}{l}{\textsc{tabresnet} search space, plus:} \\
& \texttt{weight\_norm} & $[10^{-5},10^{-1}]^\dagger$ \\
\midrule

\textsc{tabnet}
& \texttt{n\_d} & $[8,128]^{\mathrm{i}}$ \\
& \texttt{n\_steps} & $[3,10]^{\mathrm{i}}$ \\
& \texttt{gamma} & $[1.0,2.0]$ \\
& \texttt{lambda\_sparse} & $[10^{-5},10^{-1}]^\dagger$ \\
& \texttt{learning\_rate} & $[10^{-4}, 3\times10^{-1}]^\dagger$ \\
& \texttt{weight\_decay} & $[10^{-5},10^{-1}]^\dagger$ \\
\midrule

\textsc{tabpfn}
& \texttt{n\_estimators} & $[1,128]^{\mathrm{i}}$ \\
& \texttt{softmax\_temp} & $[10^{-5},1.0]$ \\
& \texttt{balance\_probas} & $\{\mathrm{True},\mathrm{False}\}$ \\
& \texttt{avg\_pre\_softmax} & $\{\mathrm{True},\mathrm{False}\}$ \\
\bottomrule
\end{tabular}%
}
\end{table}

%% file: optuna_runtime_averages.tex
\begin{table*}[t]
    \centering
    \caption{Computational cost and hyperparameter search completion across 20 datasets.
Training times are first averaged over the four cross-validation runs for each dataset and hyperparameter configuration.
Under ``Hyperparameter search'', ``Mean fitting'' additionally averages these times over HPO trials; under ``Selected model'', ``Fitting'' refers to the best-performing configuration, and ``Inference'' is the mean prediction time per instance over 30 instances timed individually.
All runtime values are then averaged across datasets and reported in seconds.
``Partial'' reports the number of datasets with fewer than 50 Optuna trials and the mean number of trials performed on those datasets; a dash indicates that all 20 datasets completed 50 trials.
Execution devices are shown in parentheses; CPU-based methods use all available threads. For \textsc{tabpfn}, only inference time is reported because its fitting procedure differs structurally from that of the other methods.}
\label{tab:runtime}
    \tiny
    \setlength{\tabcolsep}{3pt}
    \resizebox{\linewidth}{!}{%
    \begin{tabular}{@{}lrrrr@{\hspace{4mm}}|lrrrr@{}}
        \toprule
        & \multicolumn{2}{c}{Hyperparameter search}
        & \multicolumn{2}{c}{Selected model}
        & & \multicolumn{2}{c}{Hyperparameter search}
        & \multicolumn{2}{c}{Selected model} \\
        \cmidrule(lr){2-3}
        \cmidrule(lr){4-5}
        \cmidrule(lr){7-8}
        \cmidrule(lr){9-10}
        Model & Mean fitting & Partial & Fitting & Inference
        & Model & Mean fitting & Partial & Fitting & Inference \\
        \midrule
        \textsc{hndt} (GPU)
            & 19.5 & --- & 24.7 & 0.00187
        & \textsc{hndt} (GPU)
            & 19.5 & --- & 24.7 & 0.00187 \\
        \midrule
        \textsc{logreg} (CPU)
            & 0.631 & --- & 0.908 & 0.000156
        & \textsc{rf} (CPU)
            & 0.814 & --- & 0.854 & 0.153 \\
        \textsc{cdt} (CPU)
            & 0.0192 & --- & 0.0240 & 0.000205
        & \textsc{catb} (CPU)
            & 3.81 & --- & 3.66 & 0.0153 \\
        \textsc{qdt} (CPU)
            & 0.152 & --- & 0.0603 & 0.000274
        & \textsc{grande} (GPU)
            & 110 & 4/23.25 & 108 & 0.0339 \\
        \textsc{dndt} (GPU)
            & 19.8 & --- & 20.2 & 0.000738
        & \textsc{dofen} (GPU)
            & 72.1 & 1/10 & 110 & 0.0472 \\
        \textsc{gradtree} (GPU)
            & 19.1 & --- & 14.2 & 0.0492
        & \textsc{ebm} (CPU)
            & 80.9 & 3/30 & 129 & 0.00230 \\
        \textsc{dtsn} (GPU)
            & 29.2 & --- & 18.9 & 0.000620
        & \textsc{imn} (GPU)
            & 5.67 & --- & 7.49 & 0.00134 \\
        \textsc{mlp} (GPU)
            & 10.8 & --- & 6.20 & 0.000574
        & \textsc{tabnet} (GPU)
            & 99.4 & 4/39 & 86.5 & 0.0393 \\
        \textsc{tabresnet} (GPU)
            & 5.77 & --- & 5.17 & 0.00109
        & \textsc{tabpfn} (GPU)
            & --- & 1/38 & --- & 13.1 \\
        \bottomrule
    \end{tabular}
}
\end{table*}